%% file: main.tex
\documentclass{article}
\usepackage{iclr2027_conference,times}

\usepackage{hyperref}
\usepackage{url}
\usepackage{placeins}

\input{commands}

\title{SWE-kernel-bench: A Live Benchmark for GPU Kernel Generation}

\author{%
  Matan Orbach \quad Yoav Kantor \quad Ariel Gera \quad Assaf Toledo \\
  IBM Research
}

\iclrfinalcopy
\begin{document}

\maketitle
\fancyhead{}

\begin{abstract}
\input{sections/00-abstract}
\end{abstract}

\input{sections/01-introduction}

\input{sections/02-related}

\input{sections/03-task-anatomy}

\input{sections/04-discovery}

\input{sections/05-extraction}

\input{sections/06-measurement}

\input{sections/07-dataset}

\input{sections/08-results}
\input{sections/10-discussion}

\input{sections/11-conclusion}

\bibliographystyle{iclr2027_conference}
\bibliography{refs}

\clearpage
\appendix
\input{sections/appendix-dataset}

\input{sections/appendix-prompts}

\input{sections/appendix-results}

\FloatBarrier
\input{sections/appendix-artifact}

\end{document}

%% file: commands.tex
\usepackage[T1]{fontenc}
\usepackage{booktabs}
\usepackage{multirow}
\usepackage{graphicx}
\usepackage{xcolor}
\usepackage{amsmath}
\usepackage{amssymb}
\usepackage{siunitx}
\usepackage{xspace}
\xspaceaddexceptions{\%}
\usepackage[most]{tcolorbox}
\hypersetup{hidelinks}
\usepackage{enumitem}

\newcommand{\tableRef}[1]{Table~\ref{#1}}
\newcommand{\sectionRef}[1]{\S\ref{#1}}
\newcommand{\figureRef}[1]{Figure~\ref{#1}}

\newcommand{\source}{source\xspace}            %
\newcommand{\gold}{gold\xspace}                %
\newcommand{\solution}{solution\xspace}  %
\newcommand{\harness}{workload harness\xspace} %
\newcommand{\oneshot}{\textit{oneshot}\xspace}
\newcommand{\gputools}{\textit{gpu-tools}\xspace}
\newcommand{\oneshotup}{oneshot\xspace}
\newcommand{\gputoolsup}{gpu-tools\xspace}

\newcommand{\ours}{\textsc{SWE-kernel-bench}\xspace}
\newcommand{\kb}{KernelBench\xspace}
\newcommand{\rtb}{RealisticTritonBench\xspace}
\newcommand{\swebench}{SWE-bench\xspace}

\newcommand{\goldRelativeSpeedup}{\emph{gold-relative speedup}\xspace} %

\newcommand{\maxExtractionIters}{3\xspace}
\newcommand{\numTasks}{160\xspace}
\newcommand{\numTasksCuda}{88\xspace}
\newcommand{\numTasksTriton}{71\xspace}
\newcommand{\numTasksOther}{1\xspace}
\newcommand{\numLibraries}{10\xspace}
\newcommand{\goldMedianSpeedup}{1.77}
\newcommand{\goldGeomeanSpeedup}{3.19}
\newcommand{\goldMedianCuda}{1.79}
\newcommand{\goldMedianTriton}{1.75}
\newcommand{\strongestPassRate}{58\%\xspace}
\newcommand{\strongestCorrectRate}{92\%\xspace}
\newcommand{\numDecomposedPRs}{363\xspace}
\newcommand{\numDecomposedKernelOptimize}{46\xspace}
\newcommand{\numDecomposedKernelGenerate}{317\xspace}
\newcommand{\numExtractionCandidates}{511\xspace}
\newcommand{\numExtractionAccepted}{237\xspace}
\newcommand{\numExtractionUnextractable}{183\xspace}
\newcommand{\numExtractionExhausted}{79\xspace}
\newcommand{\numExtractionTimeout}{5\xspace}
\newcommand{\numExtractionAuditRejected}{7\xspace}
\newcommand{\decomposeTurns}{11.0\xspace}
\newcommand{\extractTurns}{33.1\xspace}
\newcommand{\reviewTurns}{12.0\xspace}
\newcommand{\avgLoopIters}{1.9\xspace}
\newcommand{\decomposeTokensM}{0.15M\xspace}
\newcommand{\extractTokensM}{1.4M\xspace}
\newcommand{\reviewTokensM}{0.38M\xspace}
\newcommand{\decomposeCost}{0.35\xspace}
\newcommand{\extractCost}{2.70\xspace}
\newcommand{\reviewCost}{0.92\xspace}
\newcommand{\numGateDropped}{77\xspace}
\newcommand{\numGateExplicitExclusions}{1\xspace}
\newcommand{\numGateInsufficientSpeedup}{55\xspace}
\newcommand{\numGateCorrectness}{13\xspace}
\newcommand{\numGateDeterministicInputs}{5\xspace}
\newcommand{\numGateBenchmarkError}{3\xspace}
\newcommand{\numChallengingTasks}{35\xspace}
\newcommand{\pctChallengingTasks}{22\%\xspace}
\newcommand{\numChallengingSlow}{35\xspace}
\newcommand{\frontierPassRateMin}{34\%\xspace}
\newcommand{\frontierPassRateMax}{58\%\xspace}
\newcommand{\deepSeekPassRateMin}{8\%\xspace}
\newcommand{\deepSeekPassRateMax}{12\%\xspace}
\newcommand{\gptOssPassRateMin}{2\%\xspace}
\newcommand{\gptOssPassRateMax}{3\%\xspace}
\newcommand{\kimiOneshotCorrectRate}{39\%\xspace}
\newcommand{\kimiGpuToolsCorrectRate}{67\%\xspace}
\newcommand{\modelClaude}{Opus 5\xspace}
\newcommand{\modelClaudeFull}{Claude Opus 5\xspace}
\newcommand{\modelGPT}{GPT-5.6\xspace}
\newcommand{\modelGPTFull}{GPT-5.6 Sol\xspace}
\newcommand{\modelGeminiFull}{Gemini 3.1 Pro\xspace}
\newcommand{\modelQwen}{Qwen3.5\xspace}
\newcommand{\modelQwenFull}{Qwen3.5-397B-A17B-FP8\xspace}
\newcommand{\modelGptOssFull}{gpt-oss-120b\xspace}
\newcommand{\modelMiniMaxFull}{MiniMax-M2.5\xspace}
\newcommand{\modelDeepSeekFull}{DeepSeek-V4-Pro\xspace}
\newcommand{\modelKimiFull}{Kimi-K2.5\xspace}
\newcommand{\funnelMined}{55{,}210\xspace}
\newcommand{\funnelFiltered}{35{,}961\xspace}
\newcommand{\funnelCategorized}{5{,}655\xspace}
\newcommand{\funnelReview}{1{,}309\xspace}
\newcommand{\numCategories}{11\xspace}
\newcommand{\gateCostUsd}{\$308\xspace}
\newcommand{\gateCostPerPr}{\$0.05\xspace}

\newcommand{\spearmanGoldSpeedupCorrectness}{0.008}
\newcommand{\spearmanGoldSpeedupPass}{-0.057}
\newcommand{\spearmanGoldSpeedupAgentSpeedup}{-0.460}

\newcommand{\numClaudeAssistedTasks}{13\xspace}
\newcommand{\numClaudeAssistedPRs}{11\xspace}

\newcommand{\overlapNumTasks}{160\xspace}
\newcommand{\overlapKernelBenchTasks}{270\xspace}
\newcommand{\overlapTritonBenchTasks}{350\xspace}
\newcommand{\overlapTritonBenchBinaryKappa}{0.607\xspace}
\newcommand{\overlapKernelBenchBothUnmatched}{157\xspace}
\newcommand{\overlapKernelBenchBothUnmatchedPercent}{98.1\%\xspace}
\newcommand{\overlapKernelBenchSameCounterpart}{3\xspace}
\newcommand{\overlapKernelBenchBothMatched}{3\xspace}
\newcommand{\overlapKernelBenchCounterpartAgreement}{100.0\%\xspace}
\newcommand{\overlapTritonBenchBothUnmatched}{113\xspace}
\newcommand{\overlapTritonBenchBothUnmatchedPercent}{70.6\%\xspace}
\newcommand{\overlapTritonBenchSameCounterpart}{20\xspace}
\newcommand{\overlapTritonBenchBothMatched}{25\xspace}
\newcommand{\overlapTritonBenchCounterpartAgreement}{80.0\%\xspace}

\newcommand{\HCClaudeOneMiniCorrectPct}{92\%\xspace}
\newcommand{\HCClaudeOneMiniGoldPct}{54\%\xspace}
\newcommand{\HCClaudeOneNativeCorrectPct}{80\%\xspace}
\newcommand{\HCClaudeOneNativeGoldPct}{38\%\xspace}

\newcommand{\HWAmpereClaudePassPct}{48\xspace}
\newcommand{\HWAmpereCodexPassPct}{63\xspace}
\newcommand{\HWAmpereModelGap}{+15.1\xspace}
\newcommand{\HWArchitectureExcluded}{41\xspace}
\newcommand{\HWCandidates}{119\xspace}
\newcommand{\HWHopperClaudePassAdvantage}{+19.8\xspace}
\newcommand{\HWHopperClaudePassPct}{58\xspace}
\newcommand{\HWHopperCodexPassPct}{39\xspace}
\newcommand{\HWPRs}{95\xspace}
\newcommand{\HWReleaseTasks}{160\xspace}
\newcommand{\HWTasks}{106\xspace}

\newcommand{\manualReviewGoldMean}{4.80\xspace}
\newcommand{\manualReviewLowTasksPercent}{23\%\xspace}
\newcommand{\manualReviewMeasurementMean}{4.30\xspace}
\newcommand{\manualReviewMinimum}{3\xspace}
\newcommand{\manualReviewNumLowRatings}{10\xspace}
\newcommand{\manualReviewNumLowTasks}{7\xspace}
\newcommand{\manualReviewNumQuestions}{four\xspace}
\newcommand{\manualReviewNumRatings}{120\xspace}
\newcommand{\manualReviewNumReviewers}{four\xspace}
\newcommand{\manualReviewNumTasks}{30\xspace}
\newcommand{\manualReviewNumWorkloadConcernTasks}{three\xspace}
\newcommand{\manualReviewOverallMean}{4.42\xspace}
\newcommand{\manualReviewSourceMean}{4.37\xspace}
\newcommand{\manualReviewTaskMinutesMaximum}{35\xspace}
\newcommand{\manualReviewTaskMinutesMinimum}{15\xspace}
\newcommand{\manualReviewTasksPerReviewerMaximum}{ten\xspace}
\newcommand{\manualReviewTasksPerReviewerMinimum}{five\xspace}
\newcommand{\manualReviewWorkloadsMean}{4.23\xspace}

\newcommand{\numGenerationDraws}{three\xspace}

%% file: sections/00-abstract.tex
We introduce \ours, a live GPU kernel optimization benchmark that is
periodically refreshed with new tasks derived from performance improvements
merged into widely used open-source repositories.
Its automated pipeline converts merged pull requests into tasks, each pairing an
unoptimized \source implementation with the corresponding maintainer-reviewed
and shipped \gold implementation.
The benchmark evaluates whether coding agents can attain this performance target
while preserving correctness.
The first release contains \numTasks tasks from \numLibraries production
repositories and spans CUDA and Triton.
Evaluating the benchmark on NVIDIA H100 with eight contemporary agentic systems shows that the
best-performing system produces correct kernels for \strongestCorrectRate of
tasks, yet matches or exceeds \gold performance on only \strongestPassRate,
revealing substantial headroom in real-world GPU kernel optimization.
\ours is available at
\url{https://github.com/IBM/swe-kernel-bench}.

%% file: sections/01-introduction.tex
\section{Introduction}
\label{sec:intro}

Optimizing GPU kernels demands expert reasoning about memory movement, parallelism, compiler behavior, and hardware-specific features~\citep{kernelsurvey,kernelbench,cudaagent}.
Coding agents could help automate this work, but evaluating whether such agents can provide real value requires benchmarks that are grounded in current production optimization problems, and the solutions shipped to address them.

Building such a benchmark is challenging.
It must represent real engineering work, cover diverse and demanding tasks, and support evaluation within a particular deployment context, such as a target hardware platform or class of optimization.
Most importantly, the problems worth optimizing and the kernel optimizations that deliver meaningful value continually change as libraries, compilers, workloads, and hardware evolve.
At the same time, as coding agents advance, static task sets can saturate and lose their ability to distinguish among them.
A useful evaluation must therefore incorporate new tasks over time, motivating recent work on live software benchmarks~\citep{livecodebench,swebenchlive,swerebench}.

To meet these requirements, we introduce \ours (\figureRef{fig:pipeline}), a GPU kernel optimization benchmark constructed automatically from merged performance pull requests (PRs) in widely used open-source repositories.
These PRs record concrete performance problems and the optimized implementations that maintainers reviewed, accepted, and shipped, grounding benchmark tasks in production engineering practice.
Repository-scale mining makes the benchmark live: it produces diverse tasks at scale and supports continual refreshes as additional performance PRs become available.
Selecting repositories, kernel-change categories, and target hardware allows
the benchmark to be configured for a particular deployment context.
As hardware evolves, the pipeline can construct new tasks from production
optimizations targeting the new devices, retaining their shipped implementations
as \gold performance targets.
The pipeline accommodates heterogeneous changes without requiring a prescribed
PR structure or dedicated tests.

The \ours pipeline (\sectionRef{sec:construction}) first mines merged PRs from selected repositories and filters them to identify GPU kernel performance changes suitable for benchmarking.
For each selected PR, it extracts an unoptimized reference code, called the \textit{\source}, and retains the accepted optimized implementation as the \textit{\gold}.
The pipeline also constructs a matched \harness and packages the artifacts as a standalone task with a shared calling convention.
An agent receives the source but not the gold, and is tasked with producing a solution that matches or exceeds the gold performance.
\figureRef{fig:example-task} shows an abridged example task.

Using this methodology, we construct our first benchmark release -- a benchmark for kernel generation and optimization, comprising \numTasks tasks from \numLibraries production libraries (\sectionRef{sec:dataset}), with gold implementations in both CUDA and Triton~\citep{triton}.
While the construction methodology is not tied to a particular architecture, the current benchmark focuses on tasks runnable on NVIDIA H100 GPUs.
The shipped optimizations provide substantial headroom, outperforming their source implementations by a median of \goldMedianSpeedup$\times$.

We then evaluate eight leading models on H100, each deployed within a coding-agent harness, in two settings: without GPU access and with compilation, correctness, timing, and profiling feedback (\sectionRef{sec:results}).
The strongest configuration produces correct kernels on \strongestCorrectRate of attempted tasks, but matches or beats the shipped gold performance on only \strongestPassRate.
Hardware feedback improves correctness for every evaluated system, yet the gap between correctness and matching gold shows that generating functional kernels does not imply reproducing production-level optimization.

\input{figures/fig-pipeline}

\input{figures/fig-example-task}

Our contributions are as follows:
\begin{itemize}[leftmargin=1.5em]

\item \textbf{A live benchmark grounded in shipped GPU optimizations.}
The first release of \ours comprises \numTasks standalone tasks from \numLibraries production
libraries, including \numTasksCuda CUDA and \numTasksTriton Triton gold
implementations.
Each task pairs a real pre-optimization source with a maintainer-accepted gold that satisfies the correctness and performance admission criteria on the target hardware (\sectionRef{sec:dataset}).
Periodic releases will add tasks from newly merged PRs.

  \item \textbf{A method for scalable benchmark construction from heterogeneous kernel-related repositories.}
    Our automated pipeline requires neither per-task manual construction nor pre-existing repository tests (\sectionRef{sec:construction}).

  \item \textbf{An eight-system study of current kernel-optimization capabilities.}
    We evaluate eight leading coding systems 
    on the first \ours release (\sectionRef{subsec:leaderboard}), finding that it leaves considerable headroom for improvement.
\end{itemize}

%% file: figures/fig-pipeline.tex
\begin{figure}[t]
  \centering
  \includegraphics[width=\linewidth]{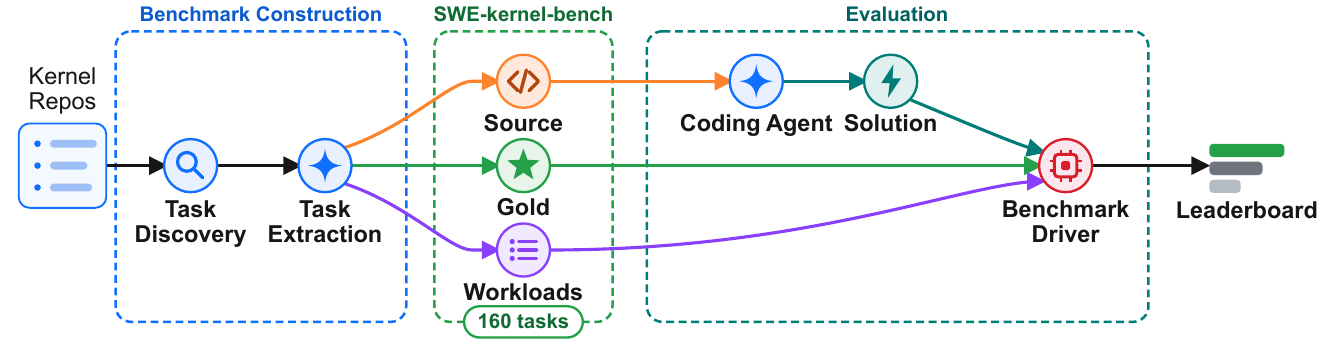}
  \caption{Evaluating coding agents with \ours.
  Discovery mines performance optimizations from real-world engineering
  contributions, and extraction converts them into standalone tasks
  (\sectionRef{sec:construction}).
  Each task comprises a \textit{\source} implementation, a \textit{\gold}
  implementation that defines the performance target, and a set of
  \emph{workloads}.
  Coding agents optimize the \source, and their solutions are benchmarked
  against the \gold to produce the performance leaderboard
  (\sectionRef{sec:results}).}
  \label{fig:pipeline}
\end{figure}

%% file: figures/fig-example-task.tex
\begin{figure}[t]
  \centering
  \includegraphics[width=\textwidth]{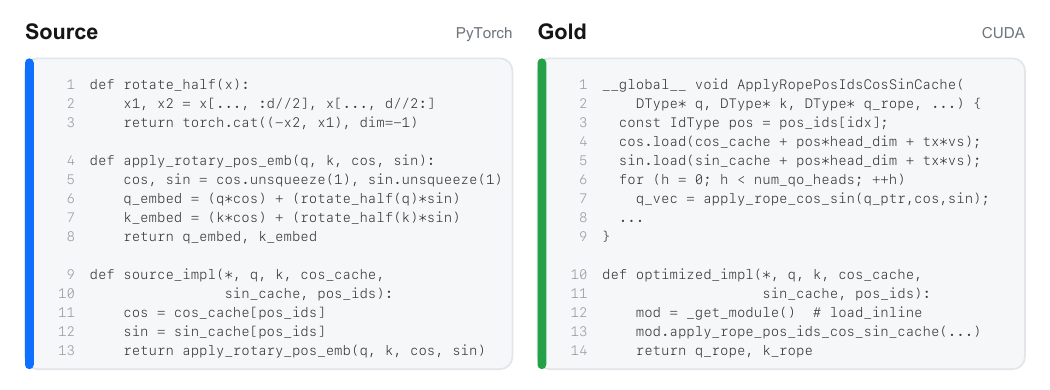}
  \caption{A \ours task (\sectionRef{sec:task}) includes the \textit{\source}
  task definition, the \textit{\gold} performance target, and the relevant
  \emph{workloads} (see App.~\ref{app:example-task}).
  The \source and gold codes  use a shared calling convention.
  Agents solve tasks starting from the \source alone.
  }
  \label{fig:example-task}
\end{figure}

%% file: sections/02-related.tex
\section{Related work}
\label{sec:related}

\paragraph{Tasks from software history.}
\swebench~\citep{swebench} established repository history as a benchmark source: a repository
state defines the task, and a merged change demonstrates
solvability. Performance-oriented successors mine
optimizations from general software, relying on repository tests, manual
workloads, or tests generated from commit context~\citep{sweperf,sweefficiency,gso}.
A growing line of works extends this paradigm to \emph{live} benchmarks, periodically refreshed from a stream of newly created, date-stamped instances rather than frozen at
release~\citep{livecodebench,swebenchlive,swerebench, livekbench}. \ours specializes these approaches for GPU kernels, with a fully automated pipeline that extracts the changed computation and its shipped optimization into standalone programs, and automatically synthesizes correctness and performance workload tests.

\paragraph{Kernel benchmarks.} A growing number of benchmarking works evaluate automated kernel generation capabilities. These works differ along multiple axes, including the provenance of the kernel tasks, the methods for curating the benchmark, and the performance targets that agents are measured against. Benchmarks like \kb~\citep{kernelbench} and TritonBench~\citep{tritonbench} focus on closed sets of operators, exercising kernel generation at different levels;
works like CUDAEval \citep{cudaeval} opt for a more bottom-up approach, mining from large-scale kernel code data and relying on LLM-assisted extraction and categorization to automate the benchmark curation process.

More recently, some works have focused on benchmarking that is more grounded in real production behavior. FlashInfer-Bench \citep{flashinferbench} extracts kernel workloads by serving a set of popular LLMs against a dataset of user prompts, whereas Atrex-Bench \citep{atrexbench} relies on automatic extraction from production inference traces that were collected over time. \rtb~\citep{realistictritonbench} is the closest work to ours in terms of task provenance, deriving kernel generation problems from merged PRs; their construction pipeline, however, involved substantial human effort, resulting in manual curation of $31$ Triton tasks from roughly $2{,}000$ candidates.

Unlike these prior works, \ours is a live, scalable and configurable benchmark for real shipped kernel optimizations in production code, relying on a fully automated pipeline that requires no human intervention.
To our knowledge, \ours is the first kernel-generation benchmark to combine real-world developer changes, fully automated task construction, and a continuously refreshable benchmark corpus.

%% file: sections/03-task-anatomy.tex
\section{Benchmark construction}
\label{sec:construction}

Benchmark construction consists of a two-stage pipeline.
A \emph{task discovery} phase mines performance PRs
suitable for the benchmark.
Then, \emph{task extraction} distills each PR into one or more standalone, runnable tasks.
We now detail the tasks structure and their construction.

\subsection{Task Structure}
\label{sec:task}

A task in \ours consists of three artifacts extracted from a merged PR:

\begin{itemize}[leftmargin=1.5em,itemsep=.5em]

\item The \textit{\source} is an unoptimized reference implementation that defines the task.
It is constructed either from the pre-PR implementation, or from a reference implementation added by the PR.

\item The \textit{\gold} is the optimized implementation shipped by the PR, setting the performance target.

\item The \emph{workload} defines the input shapes and data types used for evaluation, together with a random seeded input generator, grounded in the PR or surrounding repository code.

\end{itemize}

The \source and \gold are standalone implementations with a shared call signature, allowing a generic driver to execute every task without installing the original repository or running its full application stack.
App.~\ref{app:example-task} presents an example benchmark task.

%% file: sections/04-discovery.tex
\subsection{Task discovery}
\label{sec:discovery}

The task discovery phase identifies performance-optimization PRs that can be
converted into self-contained benchmark tasks.
It operates as a data-mining funnel: inexpensive stages process many PRs, while
progressively more compute-intensive stages evaluate increasingly selective
subsets.

The funnel begins with merged PRs from open-source GPU projects, including
serving engines, kernel libraries, compilers, and array frameworks
(App.~\ref{app:repos}).
A rule-based filter removes empty, documentation-only, and configuration-only
changes, then retains PRs containing GPU-related terms or structural signals in
their metadata, file paths, or diffs.
Next, a model (\textit{\modelGptOssFull}) summarizes each PR and assigns it to one or more of the
\numCategories kernel-change categories --- or rejects it as irrelevant --- using
the definitions in App.~\ref{app:categories} and the prompt in
App.~\ref{subsec:discovery-prompts}.
This benchmark release targets two categories: \texttt{kernel-generate}, which
introduces a GPU kernel, and \texttt{kernel-optimize}, which improves an
existing kernel without changing its computation.
Future live releases will include PRs from other categories as well.

A frontier model (\textit{\modelClaudeFull}) then reviews candidates carrying at least one of these
categories, verifying that: (i) the PR indeed belongs to one of them, which the
review settles by selecting the single best fit; (ii) a defensible
before-and-after computation exists; (iii) the computation and synthetic inputs
can be isolated; and (iv) the PR reports a speedup.
The review also assigns each candidate an estimated difficulty and confidence
score.
App.~\ref{subsec:discovery-prompts} provides the full gating prompt.
Passing PRs proceed to task extraction.

The funnel is highly selective.
From \funnelMined merged PRs across 23 repositories, the deterministic filter
retained \funnelFiltered at negligible cost.
The categorizer identified \funnelCategorized as \texttt{kernel-generate} or
\texttt{kernel-optimize}, and frontier review advanced \funnelReview to
extraction.
Only this discovery stage uses an expensive frontier model, costing
\gateCostUsd in total, or about \gateCostPerPr per candidate PR.

%% file: sections/05-extraction.tex
\input{figures/fig-extraction-loop}

\subsection{Task extraction}
\label{sec:extraction}

Task extraction converts PRs that pass discovery into self-contained benchmark
tasks.
Given a PR URL, the procedure analyzes the change and its repository context to
produce the \source, \gold, and \harness files defined in
\sectionRef{sec:task}, together with metadata and provenance records.
Because a single PR may contain multiple independently benchmarkable
optimizations, it can yield multiple task candidates.
Candidates that cannot be extracted faithfully are excluded.

We implement extraction as a three-agent pipeline
(\figureRef{fig:extraction-loop}).
First, a decomposition agent partitions each PR into independently benchmarkable
task candidates.
For each candidate, an extractor examines the repository before and after the
change and constructs the \source, \gold, and \harness files.
Every file it writes must cite the repository path, revision, and line range it
was derived from---the provenance records---and the extractor must refuse the
candidate when no such origin exists rather than invent one.
It may use a GPU self-verification tool to compile the \source and \gold
implementations and test their numerical equivalence on real hardware.
A reviewer from a different model family then independently assesses whether the
implementations faithfully represent the PR, their comparison is fair, the
workloads are grounded in the PR, and the metadata is accurate.

The reviewer returns one of three verdicts: \emph{accept}, which promotes the
task to the benchmark; \emph{skip}, which excludes it; or \emph{accept with
fixes}, which returns actionable findings to the extractor.
In the latter case, the extractor revises the candidate and resubmits it for
review.
This loop runs for at most \maxExtractionIters iterations, and only an
\emph{accept} verdict promotes a task.
We use \modelClaude for decomposition and extraction and \modelGPTFull for
review.
App.~\ref{subsec:extraction-prompts} provides all agent prompts.

\ours is a live benchmark that will grow as additional PRs are mined and
extracted. The tasks reported here form its first release.
We processed \numDecomposedPRs of the \funnelReview PRs that passed discovery.
We prioritized \texttt{kernel-generate} PRs, which account for
\numDecomposedKernelGenerate candidates, because reproducing a kernel from
scratch is expected to be more challenging than tuning an existing one.
The remaining \numDecomposedKernelOptimize form a grounded, best-first sample of
\texttt{kernel-optimize} PRs, ordered by estimated extraction difficulty
(easiest first) and confidence in that estimate (highest first).
We reserve the remaining reviewed PRs for future releases.

Decomposition produced \numExtractionCandidates task candidates, of which
\numExtractionAccepted were accepted into the corpus.
Of the remainder, \numExtractionUnextractable were skipped because a faithful
\source, \gold, and \harness could not be grounded in the PR,
\numExtractionExhausted reached the \maxExtractionIters-iteration limit without
acceptance, \numExtractionTimeout ran out the extractor's wall-clock budget, and
\numExtractionAuditRejected were dropped by a deterministic audit that rechecks
the commit and file blob identifiers each review reports against the repository.

Each agent operates within a bounded, multi-turn session.
Decomposition averaged \decomposeTurns turns per PR, while extraction and review
averaged \extractTurns and \reviewTurns turns per iteration, respectively.
Accepted tasks required \avgLoopIters iterations on average.
Mean token usage---dominated by cached input---was \decomposeTokensM per
decomposition, \extractTokensM per extraction iteration, and \reviewTokensM per
review.
Decomposition cost an average of \$\decomposeCost per PR.
Across all iterations, extraction and review cost an average of \$\extractCost
and \$\reviewCost per task candidate, respectively.
App.~\ref{app:cost-rates} describes the cost accounting.

%% file: figures/fig-extraction-loop.tex
\begin{figure}[t]
  \centering
  \includegraphics[width=\linewidth]{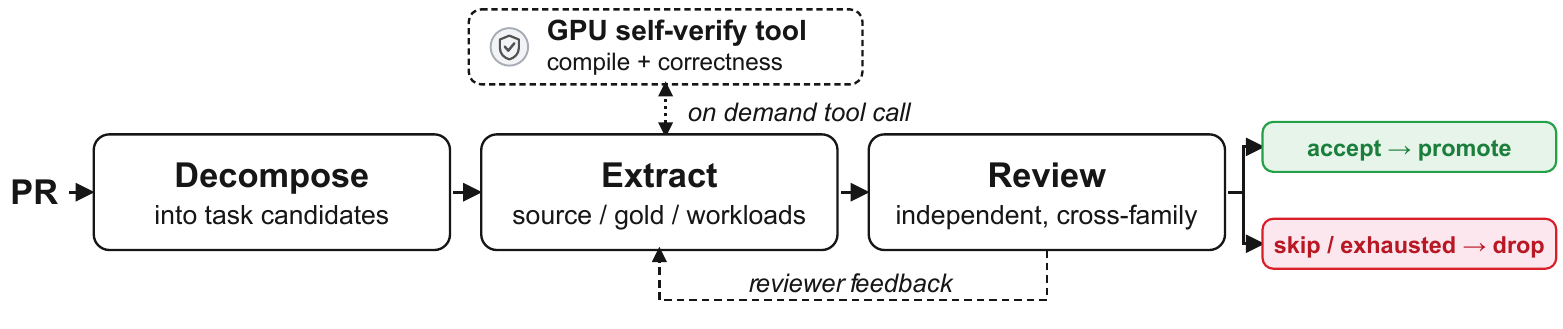}
  \caption{The \ours extraction pipeline (\sectionRef{sec:extraction}).
  A decomposition agent partitions each PR into one or more task candidates.
  Each candidate then undergoes iterative extraction and review until it is
  accepted, skipped, or reaches the iteration limit.}
  \label{fig:extraction-loop}
\end{figure}

%% file: sections/06-measurement.tex
\subsection{Speedup-gated admission}
\label{ssec:speedup}

\ours evaluates whether systems can reproduce performance improvements from
real-world PRs.
Accordingly, the final admission gate verifies that the extracted \gold
implementation is both correct and at least as fast as the \source.
We benchmark both implementations on every workload and require matching outputs
together with a geometric-mean speedup of at least $1.0\times$.
\sectionRef{subsec:measurements} details the measurement protocol.

Of the \numExtractionAccepted tasks accepted during extraction, \numTasks
constitute the first release of \ours.
Among the \numGateDropped excluded tasks, \numGateInsufficientSpeedup did not meet
the speedup threshold, \numGateCorrectness failed \source--\gold correctness
checks, \numGateDeterministicInputs used input generators that ignore the supplied
random seed, \numGateBenchmarkError raised errors during benchmarking, and
\numGateExplicitExclusions had unsupported raw-pointer inputs.

%% file: sections/07-dataset.tex
\section{\ours}
\label{sec:dataset}

\input{tables/tab-dataset}

The first release comprises \numTasks tasks constructed through the process in
\sectionRef{sec:task}, each with \source and \gold implementations and a set of
workloads (\tableRef{tab:dataset}).

The tasks originate from \numLibraries production libraries, with vLLM, SGLang,
and FlashInfer contributing the majority.
They span attention, mixture-of-experts routing, KV caching, quantization,
speculative decoding, and a smaller set of non-LLM tasks, reflecting our focus on modern ML infrastructure.

The \gold implementations comprise \numTasksCuda CUDA kernels (including
compiled CUDA-family extensions), \numTasksTriton Triton
kernels~\citep{triton}, and \numTasksOther kernel in CuTe DSL.
The \source implementations are more diverse: PyTorch reference code constitutes
the largest group, followed by unoptimized CUDA and Triton kernels, with a small
number of C++ and SciPy implementations.

The \gold implementations achieve a median speedup of $\goldMedianSpeedup\times$
and a geometric-mean speedup of $\goldGeomeanSpeedup\times$, with a pronounced
upper tail.
CUDA and Triton targets offer similar median optimization headroom
($\goldMedianCuda\times$ versus $\goldMedianTriton\times$;
App.~\ref{app:headroom}).

We evaluated extraction quality through an annotation study involving
\manualReviewNumReviewers experienced kernel developers outside the author
team.
They reviewed \manualReviewNumTasks tasks sampled uniformly without
replacement, with each reviewer assessing \manualReviewTasksPerReviewerMinimum
to \manualReviewTasksPerReviewerMaximum distinct tasks.
Reviewers rated \manualReviewNumQuestions aspects on a five-point scale:
\source fidelity, \gold fidelity, workload grounding and coverage, and
computational and measurement equivalence between \source and \gold
implementations.
Mean ratings were \manualReviewSourceMean, \manualReviewGoldMean,
\manualReviewWorkloadsMean, and \manualReviewMeasurementMean, respectively.
These results support high extraction quality, particularly for the \gold
implementations: their fidelity to upstream code provides confidence that the
reference bar used to evaluate solutions faithfully represents real developer
optimizations.
Workload coverage was a recurring reviewer concern.
App.~\ref{app:manual-extraction-review} presents the questions, score
distributions, and findings from follow-up inspection.
The identified limitations will be addressed in future \ours releases.

To assess the additional computational coverage of the first release, we
conducted a code-grounded comparison of all \overlapNumTasks tasks
against two reference benchmarks, \kb and TritonBench, using two independent
matching agents.
Each agent searched the tasks of each reference benchmark for the most
computationally similar task to each \ours task.
Shared components alone did not count as matches.
For \overlapKernelBenchBothUnmatchedPercent of \ours tasks, both agents found
no match in \kb.
The corresponding percentage for TritonBench was
\overlapTritonBenchBothUnmatchedPercent.
These exploratory results suggest substantial additional computational coverage.
App.~\ref{app:benchmark-overlap} details the experimental setup, results, and
agreement statistics between the matching agents.

As a live benchmark, \ours will evolve through versioned releases published every few months. Each version will remain immutable and publicly available to preserve reproducibility. New releases will add tasks, apply deduplication, and follow a retention/retirement policy for older tasks. Results will be published in version-specific leaderboards, so every reported score is tied to a well-defined benchmark snapshot.

%% file: tables/tab-dataset.tex
\begin{table}[t]
  \centering
  \caption{Corpus composition by source repository, \gold language, and \source
  language. \textbf{Gold med.}\ denotes the median task-level \gold speedup over
  the \source (\sectionRef{subsec:measurements}). \textbf{Source} languages are
  grouped as PyTorch, CUDA-family (including CuPy), Triton, or \textbf{Other}
  (C++ and SciPy).
  \textsuperscript{*}Other repositories comprise CuPy, JAX, and RAPIDS cuML,
  each contributing fewer than 5 tasks.}
  \label{tab:dataset}
  \resizebox{\columnwidth}{!}{%
  \begin{tabular}{lrrrrrrrrr}
    \toprule
    & & \multicolumn{3}{c}{\textbf{Gold}} & \multicolumn{4}{c}{\textbf{Source}} & \\
    \cmidrule(lr){3-5}\cmidrule(lr){6-9}
    \textbf{Repository} & \textbf{Tasks} & \textbf{CUDA} & \textbf{Triton} & \textbf{CuTe} & \textbf{PyTorch} & \textbf{CUDA} & \textbf{Triton} & \textbf{Other} & \textbf{Gold med.} \\
    \midrule
    vLLM                       &  56 &  28 &  27 &   1 &  22 &  20 &  14 &   0 & $1.77\times$ \\
    SGLang                     &  25 &  12 &  13 &   0 &   9 &   8 &   8 &   0 & $1.31\times$ \\
    FlashInfer                 &  24 &  21 &   3 &   0 &  11 &  12 &   1 &   0 & $2.87\times$ \\
    TensorRT-LLM               &  14 &  10 &   4 &   0 &  10 &   2 &   0 &   2 & $1.53\times$ \\
    TransformerEngine          &  13 &   9 &   4 &   0 &   9 &   3 &   0 &   1 & $1.47\times$ \\
    Liger-Kernel               &  12 &   0 &  12 &   0 &   6 &   0 &   6 &   0 & $1.14\times$ \\
    pytorch/ao                 &  10 &   2 &   8 &   0 &   3 &   1 &   6 &   0 & $3.08\times$ \\
    Other\textsuperscript{*}   &   6 &   6 &   0 &   0 &   0 &   4 &   0 &   2 & $59.14\times$ \\
    \midrule
    \textbf{Total} & \textbf{160} & \textbf{88} & \textbf{71} & \textbf{1} & \textbf{70} & \textbf{50} & \textbf{35} & \textbf{5} & $\mathbf{1.77\times}$ \\
    \bottomrule
  \end{tabular}
  }
\end{table}

%% file: sections/08-results.tex
\section{Results: \ours leaderboard}
\label{sec:results}

We evaluate agents on their ability to reproduce the performance improvements
achieved by the \gold implementations in the first release of \ours
(\sectionRef{sec:dataset}).
We first describe the evaluated agent configurations
(\sectionRef{subsec:agents}) and the protocols for measuring correctness and
latency (\sectionRef{subsec:measurements}), and then present the resulting
leaderboard and analysis (\sectionRef{subsec:leaderboard}).

\subsection{Agents}
\label{subsec:agents}

Each agent receives only the \source (\texttt{source.py}) and must produce an
optimized \solution (\texttt{solution.py}); both the \gold implementation and
the complete workload set are withheld.
App.~\ref{subsec:evaluation-prompts} provides the agent prompt.

We evaluate two configurations to isolate the value of hardware feedback.
In the \oneshot setting, the agent has no GPU access and therefore cannot
execute its \solution.
In the \gputools setting, the agent can invoke four tools on the target GPU:
\begin{itemize}[leftmargin=1em]
    \item \texttt{compile} executes the candidate to detect syntax,
      compilation, and kernel-launch errors.
    \item \texttt{check} runs the \source and candidate on agent-specified
      inputs and reports their maximum absolute output error.
    \item \texttt{time} verifies correctness, measures median candidate
      latency, and reports speedup relative to the \source.
    \item \texttt{NCU} profiles candidate execution with NVIDIA Nsight Compute,
      reporting per-kernel latency, compute and DRAM throughput, occupancy,
      register and shared-memory usage, roofline utilization, dominant
      warp-stall causes, and a derived memory- or compute-bound classification.
\end{itemize}
In \gputools mode, the agent may freely allocate a shared budget of eight tool
calls.

We evaluate complete model--agent systems, comprising the language model,
its coding-agent harness, and the available tools.
The evaluated systems use \modelClaudeFull, \modelGPTFull, \modelGeminiFull,
\modelQwenFull, \modelGptOssFull, \modelMiniMaxFull, \modelDeepSeekFull, and
\modelKimiFull.
Our harness choices aim to reflect practical usage: \modelClaude and \modelGPT
use their native harnesses, Claude Code and Codex, respectively, while the other
models use mini-SWE-agent
\citep{yang2024sweagent}.

Given our fixed budget, we prioritize broader coverage of systems and tasks over
repeated attempts, enabling a wider cost-equivalent comparison.
The main leaderboard therefore evaluates each system once per task.
An extended assessment of generation variability limited to one system is in
App.~\ref{app:repeated-draws}.

\subsection{Benchmarking Methodology}
\label{subsec:measurements}

A common benchmark driver evaluates every task by comparing a reference
implementation with a candidate---for example, \source against \gold, or \gold
against an agent \solution---over the task's workloads.
It checks correctness and measures speedup.

\paragraph{Correctness}
For each workload, the driver samples 10 inputs and verifies that the reference
and candidate outputs agree within a predefined tolerance.
A candidate proceeds to timing only if it passes every sampled input for every
workload.
Using multiple inputs reduces the risk of accepting implementations that are
correct only for particular input values.

\paragraph{Performance}
\label{sec:scoring}
For each workload, candidate speedup is the ratio of reference latency to
candidate latency.
Per-task speedup is the geometric mean across workloads.
The same \source-to-\gold measure defines the benchmark admission criterion
described in \sectionRef{ssec:speedup}.

For each correct solution, \goldRelativeSpeedup is the geometric mean across
workloads of \gold latency divided by solution latency.
We aggregate it across correctly solved tasks with another geometric mean;
$1.0\times$ denotes \gold parity, with lower values slower and higher values faster
than \gold.
A solution \textit{passes} a task if it is correct on every workload and has
gold-relative speedup of at least $1.0\times$.
Comparing against \gold therefore measures whether the agent can reproduce an
optimization that is competitive with the one shipped in the original PR.

\paragraph{Timing protocol}
Each implementation receives 10 warm-up calls per workload.
The driver then performs 101 interleaved measurement iterations.
In each iteration, it samples an input, overwrites 256\,MB to flush the L2
cache, times the reference using CUDA events, flushes the cache again, and times
the candidate on the same input.
It discards the first iteration and reports the median of the remaining 100.
PyTorch implementations are measured with \texttt{torch.compile}~\citep{pytorch2}
to approximate optimized production
execution~\citep{kernelbenchverified,atrexbench}, whereas CUDA and Triton
implementations are benchmarked as written to avoid redundant dispatch overhead.
The main evaluation uses a single NVIDIA H100 for each measurement.
The additional hardware comparison measures solutions on A100 and H100
(App.~\ref{app:hardware-comparison}).

Warm-up excludes one-time costs such as compilation, autotuning, workspace
allocation, and GPU clock ramp-up.
Cache flushing prevents residual L2 state from influencing subsequent
measurements.
Interleaving reference and candidate measurements is important on shared GPU
clusters, where non-administrative users cannot lock GPU clocks as in
\citet{solexecbench}; because both measurements are collected by the same job on the same device in
close temporal proximity, correlated clock and thermal drift largely cancels in
their ratio.

\input{figures/fig-leaderboard-ci}

\subsection{Leaderboard}
\label{subsec:leaderboard}

\figureRef{fig:leaderboard-ci} compares H100 performance in \oneshot and
\gputools modes.
App.~\ref{app:leaderboard} reports detailed results, mean cost, token usage,
and model turns for each configuration.

As seen in the figure, systems built on frontier models like \modelClaude and \modelGPT achieve high correctness -- up to
\strongestCorrectRate. At the same time, their pass rates are low, with only
\frontierPassRateMin--\frontierPassRateMax of tasks matching or exceeding \gold performance.
Systems built on open-weight models perform significantly worse:
\modelDeepSeekFull passes \deepSeekPassRateMin--\deepSeekPassRateMax of tasks, and \modelGptOssFull
matches \gold on only \gptOssPassRateMin--\gptOssPassRateMax. The leading systems remain stable across different choices of pass threshold (App.~\ref{app:threshold-sensitivity}).
App.~\ref{app:source-language-results} further breaks down pass rates by
source implementation family; no source family consistently yields the highest
pass rate across all systems.

GPU feedback consistently improves correctness.
For example, \modelKimiFull rises from \kimiOneshotCorrectRate correctness in \oneshot mode to
\kimiGpuToolsCorrectRate in \gputools mode.
This gain is smaller for stronger models: \modelGeminiFull, \modelGPTFull, and
\modelClaude produce correct solutions in \oneshot mode for more than $75\%$ of tasks, despite the absence of hardware execution feedback.

\figureRef{fig:leaderboard-ci} also reports \goldRelativeSpeedup over correctly
solved tasks.
This metric follows the same overall pattern, with frontier models outperforming
the evaluated open-weight models.
\figureRef{fig:speedups} shows the corresponding per-task speedup distributions. 

\paragraph{Common-harness comparison}
The main leaderboard in \figureRef{fig:leaderboard-ci} aims to reflect
real-world usage: open-source models run with an open-source harness, while
Claude and GPT use their native harnesses, Claude Code and Codex.
Because harness choice can materially affect performance, we also evaluated
Claude and GPT with mini-SWE-agent on the same tasks and under the same
experimental setup.
Compared with their native harnesses, GPT's correctness is similar in both
modes; its pass rate increases slightly in \oneshot mode, while its
gold-relative speedup remains nearly unchanged.
For Claude, correctness improves most in \oneshot mode, while pass rate and
gold-relative speedup improve in both modes.
These results suggest that mini-SWE-agent is a competitive harness.
Table~\ref{tab:harness-outcomes} summarizes the metric changes, and
App.~\ref{app:harness-comparison} provides further details.

\paragraph{Training-data contamination}
Because every task is derived from a public merged pull request, a model could
potentially recall \gold code encountered during training.
We assign each task its pull request merge date, divide the tasks into four
equal-sized temporal bins, and compare each agent's pass rates before and after
its reported training cutoff.
When no cutoff is disclosed, we use the model's earliest public release as a
conservative proxy (\figureRef{fig:contamination},
App.~\ref{app:contamination}).
Memorization would predict higher pass rates on earlier, potentially observed
tasks.
Pass rates vary across temporal bins: some systems improve on later tasks,
while others decline.
The temporal analysis shows no consistent pattern of higher performance on
potentially seen tasks.

\paragraph{Hardware dependence}
GPU architectures favor different optimization strategies, raising the
question of whether system rankings established on H100 generalize to other
devices.
We therefore evaluated our two best-performing systems, \modelClaudeFull and
\modelGPTFull, with GPU tools on A100.
We selected \HWTasks tasks whose \gold implementations required only
capabilities available on A100 and, at selection, matched or exceeded
\source performance on both A100 and H100.
Agents were prompted to optimize for A100, and the resulting solutions
were evaluated against \gold on the same device.
GPT passed \HWAmpereCodexPassPct\% of tasks versus Claude's
\HWAmpereClaudePassPct\% on A100, whereas Claude led
\HWHopperClaudePassPct\% to \HWHopperCodexPassPct\% on the same tasks on H100
(\tableRef{tab:hardware-outcomes}).
This reversal shows that system rankings cannot be assumed to transfer across
GPUs.
See App.~\ref{app:hardware-comparison} for experimental details and full
results.

\paragraph{Authorship bias}
Merged PRs may also contain AI-assisted \gold implementations, potentially
favoring the model families involved in writing them.
Presumably, if assistance from a particular model family became more prevalent
over time, that family's relative performance would improve on newer tasks.
We observe no sustained trend of this kind
(App.~\ref{app:authorship-bias}).
We also examined source PRs for public disclosures of AI implementation
assistance.
Most tasks lack public attribution to a specific model family.
We identified \numClaudeAssistedTasks tasks in the first release from source PRs
with disclosed Claude implementation assistance, the largest group with explicit
model-family attribution, and compare pass counts on this subset.
The observed results provide no strong evidence of an authorship-related
advantage (details in App.~\ref{app:authorship-bias}), but the small sample
prevents ruling out authorship bias.

\paragraph{Correlates of success}
The source-to-gold speedup is weakly associated with agent correctness (Spearman
$\rho=\spearmanGoldSpeedupCorrectness$) and pass rate
($\rho=\spearmanGoldSpeedupPass$), but moderately negatively associated with
agent gold-relative speedup ($\rho=\spearmanGoldSpeedupAgentSpeedup$).
Thus, tasks with greater \source-to-\gold improvement leave agents less likely
to approach or exceed \gold performance.
We also observe moderate inter-agent agreement in per-task gold-relative speedups
(App.~\ref{app:model-correlations}).

\paragraph{Unsolved tasks}
In \numChallengingTasks of the \numTasks tasks
(\pctChallengingTasks), none of the evaluated systems successfully match gold; for \numChallengingSlow of these tasks, at least one system produces a correct
solution, indicating that the primary challenge is
producing an optimized implementation.
They provide targets for future progress.

\input{figures/fig-speedups}

\paragraph{Tool use}
In \gputools mode, all agents devote a large fraction of their tool budget to
\texttt{check}, which evaluates correctness on agent-provided probes
(App.~\ref{app:profiletools}).
Claude and Gemini devote the most calls to timing, while open-weight systems
generally use more compilation checks.

%% file: figures/fig-leaderboard-ci.tex
\begin{figure*}[t]
  \centering
  \includegraphics[width=\textwidth]{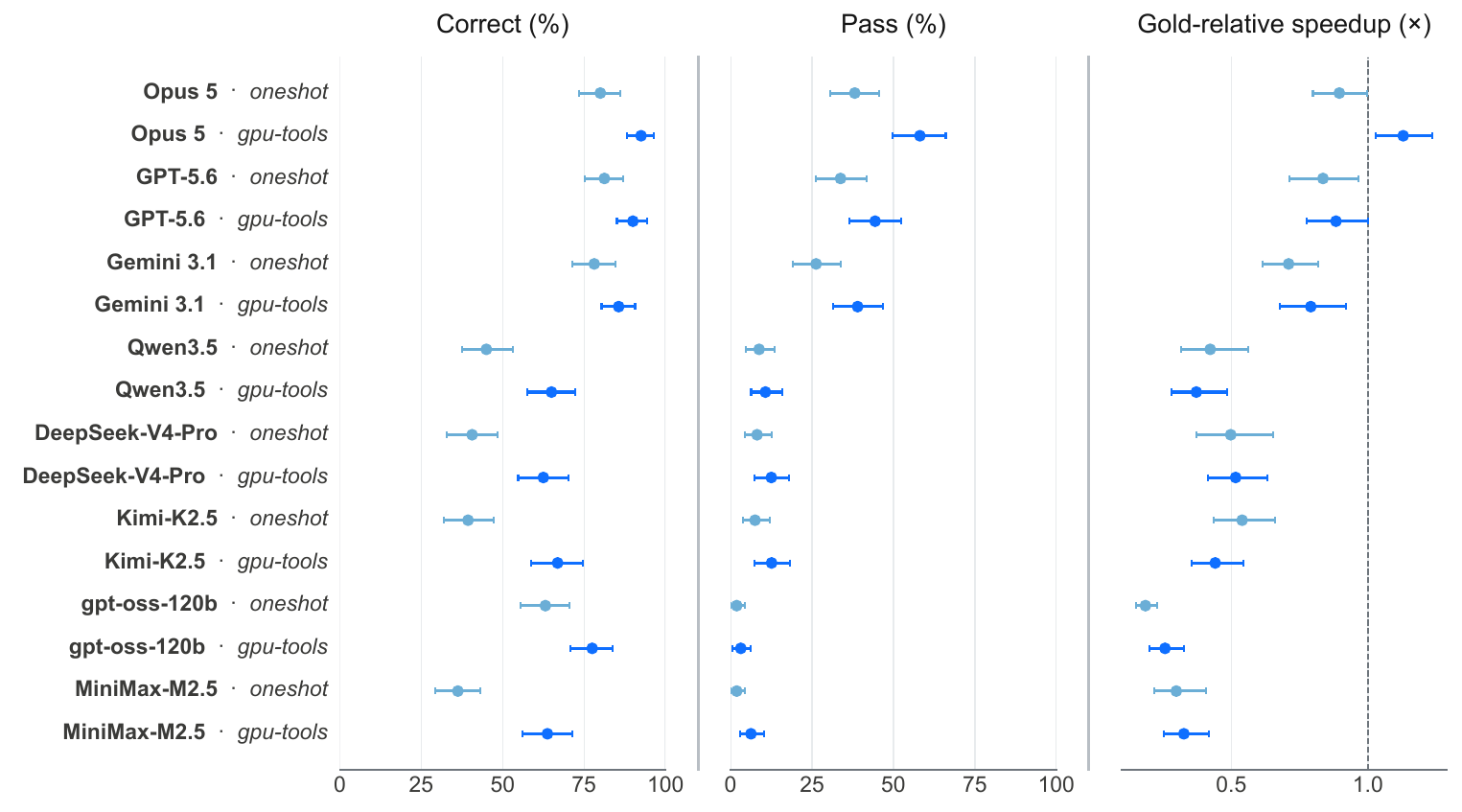}
  \caption{Kernel-optimization performance on \ours on NVIDIA H100 by
  model--agent system
  and interaction mode (\oneshot or \gputools; \sectionRef{subsec:agents}).
  We report the fraction of tasks solved correctly (\textbf{Correct}; left), the
  fraction matching or exceeding \gold performance (\textbf{Pass}; center), and
  the geometric-mean \textbf{gold-relative speedup} among correct solutions
  (right).
  Horizontal lines show bootstrapped 95\% confidence intervals.
  App. \tableRef{tab:leaderboard} reports detailed results and token-usage
  statistics.}
  \label{fig:leaderboard-ci}
\end{figure*}

%% file: figures/fig-speedups.tex
\begin{figure}[t]
  \centering
  \includegraphics[trim={0cm 1.1cm 0cm 0cm}, clip,width=\linewidth]{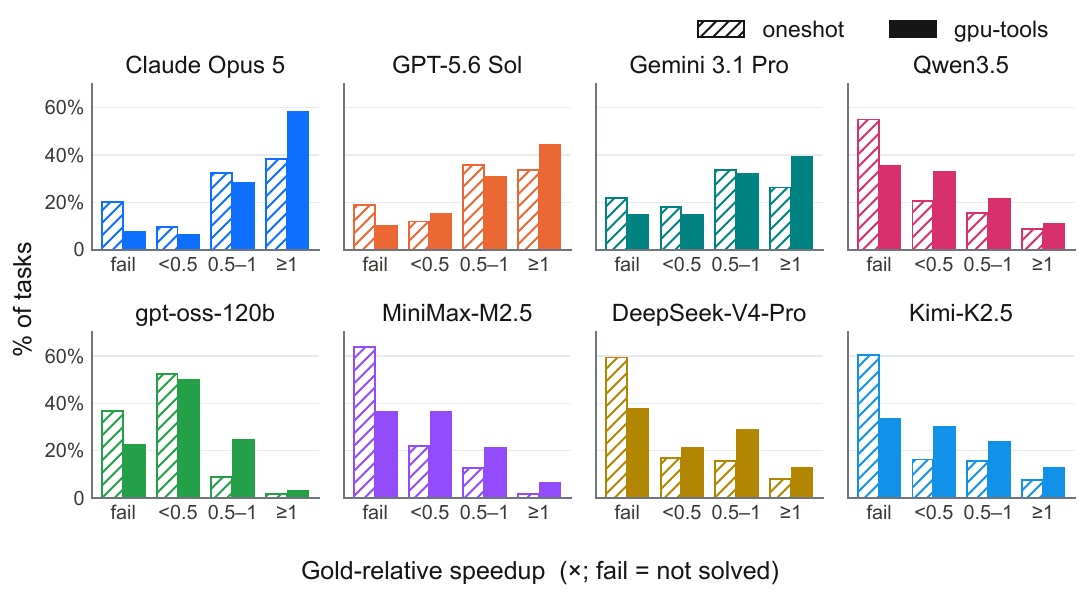}
  \caption{Per-task distributions of gold-relative speedup -- gold
  latency divided by solution latency.}
  \label{fig:speedups}
\end{figure}

%% file: sections/10-discussion.tex
\section{Discussion}
\label{sec:discussion}

Our evaluations show that current coding agents still struggle to match
production optimizations.
On H100, correctness is \strongestCorrectRate, but the
highest pass rate is only \strongestPassRate, and for A100, the highest pass rate
is \HWAmpereCodexPassPct\%.
This gap may narrow as agents improve.
Production optimization practice will also evolve, so periodically mining new
PRs will keep raising the bar set by the benchmark.

Approaches to benchmark construction trade controlled coverage for grounding in observed practice.
Top-down suites such as \kb~\citep{kernelbench} prescribe operators, enabling systematic coverage and targeted capability tests.
In contrast, \ours mines merged PRs, targeting optimizations that domain experts considered useful for production.
Automated mining scales this bottom-up approach across repositories, capturing real-world optimization work without restricting it to a predefined task inventory.

Our hardware comparison underscores the need to evaluate agents on tasks that
exercise the target device's capabilities, especially for emerging hardware.
By automatically extracting new tasks and hardware-tailored \gold
implementations from production PRs, \ours can help identify the strongest coding
systems for those devices.

Kernel optimization is particularly amenable to bottom-up construction.
The tasks that \ours extracts expose compact numerical interfaces, admit synthetic tensor inputs, and support common correctness and latency measurements across implementation languages.
These properties allow a shared driver to evaluate heterogeneous optimizations at scale.
Beyond kernels, this approach may extend to domains with isolatable changes and executable correctness and performance criteria; other domains would require more task-specific infrastructure.

%% file: sections/11-conclusion.tex
\section{Conclusion}
\label{sec:conclusion}

\ours is a live kernel generation benchmark built from merged performance PRs.
A fully automated pipeline discovers candidate changes, extracts each
optimization into a standalone task with its pre-optimization source,
maintainer-accepted implementation, and workloads, and validates the task on the
target hardware, requiring neither a prescribed PR format nor task-specific
manual engineering.
Its first release contains \numTasks CUDA and Triton tasks from \numLibraries
production libraries, each evaluated by how closely a correct agent solution
approaches the shipped implementation's performance.
Evaluating eight contemporary agentic systems on H100 reveals substantial
headroom between correct agent solutions and production \gold performance.
By continually extracting tasks and shipped \gold implementations from
production optimizations, \ours can support hardware-specific evaluations and
remain relevant as software and hardware evolve.

\section*{Acknowledgments}
We thank Gal Bloch, Benjamin Sznajder, Ohad Eytan, and Daniel Ezer for their
valuable contributions to this work.

\section*{Reproducibility statement}
To support reproducible evaluation, the first public release provides the
benchmark tasks and benchmarking code.
Each task includes the unoptimized \source, optimized \gold, evaluation
workloads, and metadata identifying its upstream pull request.
The benchmarking code supports correctness checks and performance
measurements using the protocol in \sectionRef{subsec:measurements}.
App.~\ref{app:artifact} describes the released artifacts.

\section*{AI use statement}

The released corpus is model-generated: models categorize mined pull requests,
gate candidates, decompose them into variants, and extract and review each
task's \source, \gold, and \harness files (\sectionRef{sec:discovery},
\sectionRef{sec:extraction}).
Every released task is therefore model-written code derived from a merged pull
request.

We used generative AI to implement methods and write code: the construction
pipeline, the scoring driver, and the analysis scripts that produce every
number, table, and figure in this paper.
We also used it to draft and copy-edit parts of this paper and to search and
summarize literature, which we then verified against the cited works.
We did not use it to propose or refine hypotheses, to design or critique the
methodology, or to interpret results.

We have reviewed all AI-assisted work: no reported quantity is model-written,
since every live number is a macro emitted by an analysis script reading the
corpus. The construction and scoring code was read and exercised by the
authors, and AI-drafted prose was revised by an author and checked against its
cited source.
We take responsibility for the final content of this work, including all text,
claims, and artifacts produced with the aid of generative AI.

%% file: sections/appendix-dataset.tex
\section{The benchmark dataset}
\label{app:dataset}

This appendix collects the corpus-level detail behind the benchmark: the
per-workload measurements of the example task of \figureRef{fig:example-task},
the manual extraction review and its results, the repositories mined to build it,
the category taxonomy the discovery stage assigns over, the gold-speedup
headroom of the admitted corpus, and its computational overlap with existing
benchmarks.

\subsection{Example task}
\label{app:example-task}

Table~\ref{tab:example-result} reports the per-workload measurements of the
example task whose \source and \gold code is shown in
Figure~\ref{fig:example-task}.

\input{tables/tab-example-result}

\subsection{Manual extraction review}
\label{app:manual-extraction-review}

To assess fidelity to upstream code and evaluation conditions,
\manualReviewNumReviewers experienced kernel developers outside the author
team reviewed \manualReviewNumTasks tasks sampled uniformly without
replacement.
Each reviewer assessed \manualReviewTasksPerReviewerMinimum to
\manualReviewTasksPerReviewerMaximum distinct tasks.
Each task was reviewed once to prioritize task coverage, so inter-annotator
agreement cannot be estimated.
Reviewers reported per-task annotation times of
\manualReviewTaskMinutesMinimum to \manualReviewTaskMinutesMaximum minutes.

Reviewers used a browser-based annotation tool developed for this study.
The tool displayed extracted code alongside its pinned upstream reference,
surrounding context, and extraction notes
(\figureRef{fig:manual-extraction-review}).
Reviewers could download context for agent assistance and assigned the final
ratings themselves.

Reviewers answered \manualReviewNumQuestions questions:
\begin{itemize}
  \item How faithfully does the \source preserve the upstream reference
  implementation?
  \item How faithfully does the \gold preserve the upstream computation and
  optimization?
  \item How well are the workloads and their stated coverage grounded in
  upstream evidence?
  \item How equivalent are \source and \gold in their inputs, outputs, and
  measurement setup?
\end{itemize}
They rated each question on a five-point scale, with optional explanations for
scores of 3 or below.
Table~\ref{tab:manual-extraction-review} reports the rating distributions.

\input{tables/tab-manual-extraction-review}

The ratings support high extraction quality, with an overall mean of
\manualReviewOverallMean and the highest mean of \manualReviewGoldMean for
\gold fidelity.
The high \gold fidelity rating supports confidence that the reference
implementations used to evaluate each \solution faithfully preserve upstream
developer optimizations.
The lowest observed rating was \manualReviewMinimum, recorded for
\manualReviewNumLowRatings of \manualReviewNumRatings ratings across
\manualReviewNumLowTasks tasks (\manualReviewLowTasksPercent).

Workload coverage was a recurring concern in the written explanations, raised
for \manualReviewNumWorkloadConcernTasks tasks.
One author inspected these tasks, each rated \manualReviewMinimum for workload
grounding and coverage.
Two tasks (FlashInfer \#716/e0 and \#3249/e1) retain representative subsets of
upstream test configurations.
This follows the current extraction policy but limits workload coverage.
The third (SGLang \#25460/e0) borrows appropriate workload dimensions from a
related kernel's tests because the PR provides no dedicated tests for the
extracted kernel.
Future releases will revisit workload selection, explicitly identify workloads
derived from related kernels, and document the reason for their inclusion.

\FloatBarrier
\input{figures/fig-manual-extraction-review}
\FloatBarrier

\subsection{Mined repositories}
\label{app:repos}

\tableRef{tab:mined-repos} lists all $23$ repositories passed as input to the task discovery phase (see \sectionRef{sec:discovery}). 
That phase mined merged PRs from January 2023 onwards. A 
few high-volume repositories were capped to their most recent 2{,}000 PRs.
Some repositories eventually contributed no tasks to the released benchmark.

\input{tables/tab-mined-repos}
\FloatBarrier

\subsection{Category taxonomy}
\label{app:categories}

The open-weights categorizer of \sectionRef{sec:discovery} assigns each filtered
PR one or more of the categories in \tableRef{tab:categories};
its prompt is reproduced in App.~\ref{subsec:discovery-prompts}.

\input{tables/tab-categories}

The taxonomy separates kernel authorship from adjacent forms of GPU engineering.
The first five categories concern executable kernels. Memory, compiler, and
dispatch cover surrounding runtime decisions; build and quantization may not
produce an isolatable kernel; and distributed changes often require a
multi-device harness. Fusion and existing-kernel optimization fit the current
standalone before/after contract most directly. Compiler, build, and distributed
changes would require broader task and measurement interfaces. 
\FloatBarrier

\subsection{Headroom}
\label{app:headroom}

Table~\ref{tab:headroom} gives the distribution of task-level gold speedup over
the admitted corpus, split by target language.
The median task is \goldMedianSpeedup$\times$ faster than its source, a long upper
tail pulls the geometric mean to \goldGeomeanSpeedup$\times$.

\input{tables/tab-headroom}
\FloatBarrier

\subsection{Overlap with existing benchmarks}
\label{app:benchmark-overlap}

To examine the additional computational coverage contributed by the first
release of \ours, we assessed how many of its tasks have corresponding tasks in
existing benchmarks.
Specifically, we experimented with matching against \kb~\citep{kernelbench}
and TritonBench~\citep{tritonbench}, with
\overlapKernelBenchTasks and \overlapTritonBenchTasks reference tasks, respectively.

The matching task was performed by matching agents.
Each agent received one \ours task and a reference benchmark catalog, and
searched the reference tasks for the most computationally similar task.
The inputs included the \ours task's source and gold implementations, workload
code, and metadata, together with the reference benchmark task implementations
and workload-generation code.
The matching agents were asked to report, for each task, one of three distinct
outcomes: \emph{complete match}, \emph{partial match}, or \emph{no match}.
Postprocessing produced binary matching labels, retaining matches only when
tasks had corresponding whole-task scope.
Partial matches sharing only a component, including cases where one task was
part of a larger task (e.g., standalone SwiGLU from TritonBench versus SwiGLU
fused with groupwise FP8 quantization from \ours), were considered as
\emph{no match}.
The remaining complete and partial matches were combined into \emph{match}.
Figure~\ref{fig:matching-prompt} summarizes the matching prompt.

The task was performed independently by GPT-6.1 Sol and Claude Opus 5.5 matching
agents, both with high reasoning effort.
Table~\ref{tab:benchmark-overlap} reports each agent's match and no match counts
for both reference benchmarks.
Both agents labeled \overlapKernelBenchBothUnmatched of \overlapNumTasks tasks
as \emph{no match} against \kb (\overlapKernelBenchBothUnmatchedPercent), and
\overlapTritonBenchBothUnmatched of \overlapNumTasks against TritonBench
(\overlapTritonBenchBothUnmatchedPercent).
Among \ours tasks that both agents labeled as matching, the selected reference
task was identical for
\overlapKernelBenchSameCounterpart/\overlapKernelBenchBothMatched KernelBench
matches (\overlapKernelBenchCounterpartAgreement) and
\overlapTritonBenchSameCounterpart/\overlapTritonBenchBothMatched TritonBench
matches (\overlapTritonBenchCounterpartAgreement).
For \kb, the agents agreed on the binary \emph{match}/\emph{no match}
classification of all \overlapNumTasks tasks.
For TritonBench, Cohen's $\kappa$ for the binary \emph{match}/\emph{no match}
classification across all \overlapNumTasks tasks was
\overlapTritonBenchBinaryKappa, corresponding to \emph{substantial} agreement
under the conventional scale of \citet{landiskoch1977}.

\input{tables/tab-benchmark-overlap}
\FloatBarrier

These results are exploratory computational-coverage judgments.
The agreement statistics suggest that the matching task is reasonably well
defined.
Under this protocol, many \ours tasks based on production kernels have no
corresponding task identified in the reference benchmarks.

%% file: tables/tab-example-result.tex
\begin{table}[h]
  \centering
  \caption{Per-workload performance for the task of
  \figureRef{fig:example-task}; all workloads pass correctness checks.
  Latencies are in milliseconds on an NVIDIA H100.}
  \label{tab:example-result}
  \resizebox{\columnwidth}{!}{%
  \begin{tabular}{lcccr}
    \toprule
    \textbf{Workload} & \textbf{Correct} & \textbf{Compiled (ms)} & \textbf{Gold (ms)} & \textbf{Speedup} \\
    \midrule
    \texttt{b1\_l1\_hq8\_hk8\_off0\_d128}          & yes & 0.149 & 0.028 & $5.25\times$ \\
    \texttt{b19\_l19\_hq8\_hk8\_off15\_d64}        & yes & 0.155 & 0.037 & $4.14\times$ \\
    \texttt{b99\_l19\_hq16\_hk8\_off99\_d256}      & yes & 0.168 & 0.039 & $4.28\times$ \\
    \texttt{b99\_l204\_hq16\_hk8\_off0\_d128}      & yes & 0.215 & 0.105 & $2.06\times$ \\
    \texttt{b989\_l4\_hq16\_hk8\_off99\_d128}      & yes & 0.174 & 0.049 & $3.53\times$ \\
    \texttt{b989\_l204\_hq16\_hk8\_off0\_d128\_llama31} & yes & 0.967 & 0.860 & $1.12\times$ \\
    \bottomrule
  \end{tabular}
  }
\end{table}

%% file: tables/tab-manual-extraction-review.tex
\begin{table}[ht]
  \centering
  \small
  \setlength{\tabcolsep}{4pt}
  \caption{Fidelity annotation results for \manualReviewNumTasks randomly sampled tasks,
  with \manualReviewNumQuestions questions per task rated on a one-to-five scale.
  The last columns count ratings; the total row pools all answers.}
  \label{tab:manual-extraction-review}
  \begin{tabular}{lrrrrrrr}
    \toprule
    Question & Mean & Median & 1 & 2 & 3 & 4 & 5 \\
    \midrule
    Source fidelity & 4.37 & 4 & 0 & 0 & 3 & 13 & 14 \\
    Gold fidelity & 4.80 & 5 & 0 & 0 & 1 & 4 & 25 \\
    Workload grounding and coverage & 4.23 & 4 & 0 & 0 & 4 & 15 & 11 \\
    Computation and measurement equivalence & 4.30 & 4 & 0 & 0 & 2 & 17 & 11 \\
    \midrule
    \textbf{Total} & \textbf{4.42} & \textbf{--} & \textbf{0} & \textbf{0} & \textbf{10} & \textbf{49} & \textbf{61} \\
    \bottomrule
  \end{tabular}
\end{table}

%% file: figures/fig-manual-extraction-review.tex
\begin{figure}[ht]
  \centering
  \includegraphics[width=\textwidth]{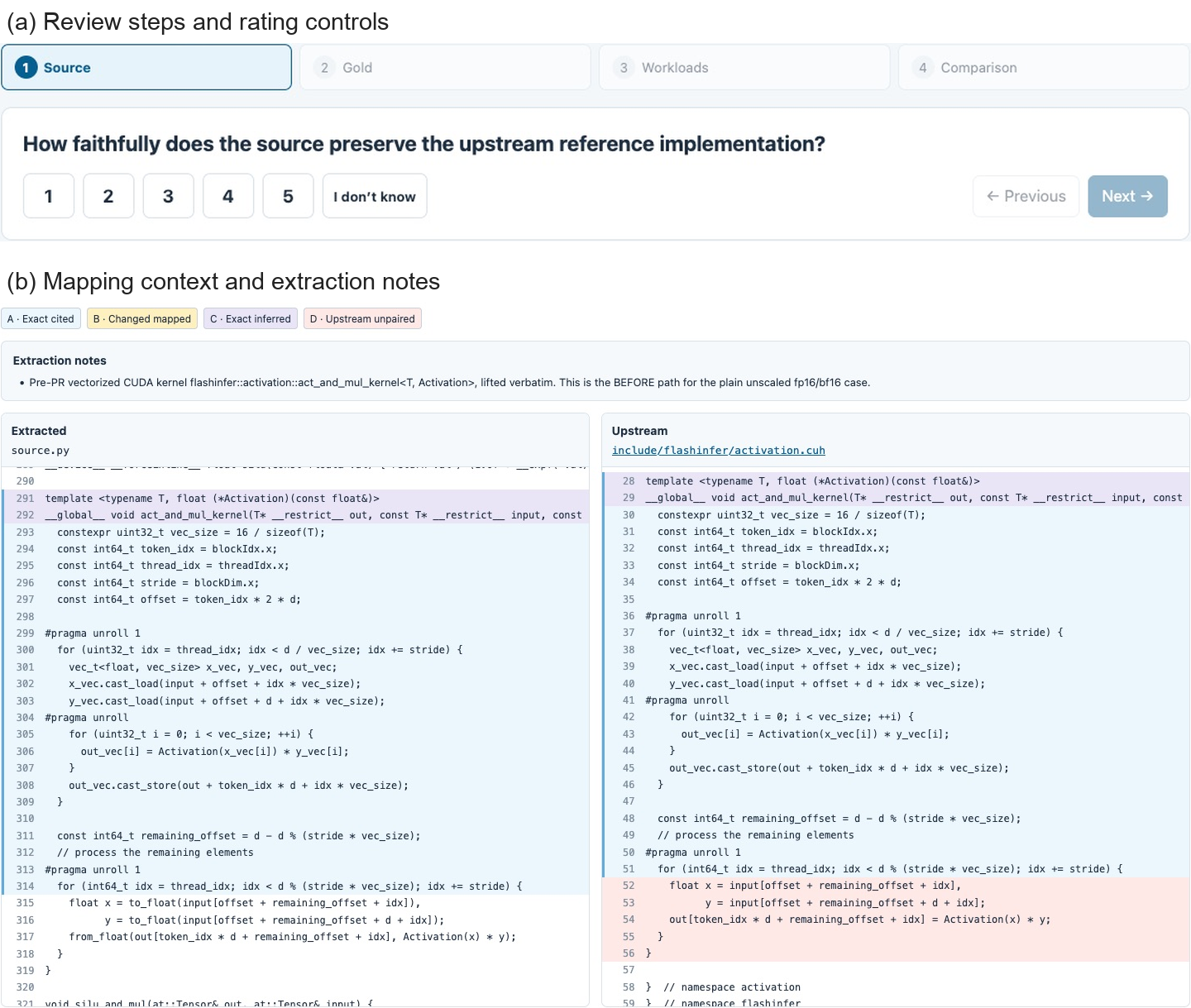}
  \caption{Manual extraction review interface. The top panel shows questions
  and rating controls; the bottom panel shows extracted code alongside its
  pinned upstream reference, with colored mappings and extraction notes.}
  \label{fig:manual-extraction-review}
\end{figure}

%% file: tables/tab-mined-repos.tex
\begin{table}[!htbp]
  \centering
  \caption{Discovery seed repositories.
  For each repository, we report the number of PRs scanned, the merge-date
  range from the earliest to latest scanned PR, and the number of benchmark
  tasks contributed.
  Rows are ordered first by tasks contributed and then by PRs scanned.}
  \label{tab:mined-repos}
  \footnotesize
  \setlength{\tabcolsep}{4pt}
  \begin{tabular}{@{}llrccr@{}}
    \toprule
    \textbf{Repository} & \textbf{Role} & \textbf{PRs scanned} & \textbf{First} & \textbf{Last} & \textbf{Tasks} \\
    \midrule
    \href{https://github.com/vllm-project/vllm}{vllm} & serving            & 18{,}001\xspace & 2023-03-01 & 2026-07-07 &  56 \\
    \href{https://github.com/sgl-project/sglang}{sglang} & serving            & 6{,}700\xspace & 2024-01-09 & 2026-07-07 &  25 \\
    \href{https://github.com/flashinfer-ai/flashinfer}{flashinfer} & kernel library     & 2{,}000\xspace & 2023-11-11 & 2026-06-17 &  24 \\
    \href{https://github.com/NVIDIA/TensorRT-LLM}{TensorRT-LLM} & serving            & 7{,}301\xspace & 2023-10-18 & 2026-07-07 &  14 \\
    \href{https://github.com/NVIDIA/TransformerEngine}{TransformerEngine} & training library   & 1{,}850\xspace & 2023-01-03 & 2026-06-17 &  13 \\
    \href{https://github.com/linkedin/Liger-Kernel}{Liger-Kernel} & kernel library     & 746\xspace & 2024-08-09 & 2026-06-16 &  12 \\
    \href{https://github.com/pytorch/ao}{ao} & quantization       & 2{,}674\xspace & 2023-11-10 & 2026-07-07 &  10 \\
    \href{https://github.com/cupy/cupy}{cupy} & array library      & 1{,}629\xspace & 2023-01-04 & 2026-06-17 &   4 \\
    \href{https://github.com/jax-ml/jax}{jax} & array/compiler     & 2{,}000\xspace & 2024-11-13 & 2026-06-17 &   1 \\
    \href{https://github.com/rapidsai/cuml}{cuml} & ML library         & 1{,}753\xspace & 2023-01-02 & 2026-06-16 &   1 \\
    \href{https://github.com/triton-lang/triton}{triton} & compiler/DSL       & 2{,}000\xspace & 2024-10-24 & 2026-06-17 &   0 \\
    \href{https://github.com/rapidsai/cudf}{cudf} & dataframe library  & 2{,}000\xspace & 2024-01-12 & 2026-06-17 &   0 \\
    \href{https://github.com/ROCm/composable_kernel}{composable\_kernel} & kernel library     & 2{,}000\xspace & 2023-07-15 & 2026-02-03 &   0 \\
    \href{https://github.com/dmlc/xgboost}{xgboost} & ML library         & 1{,}946\xspace & 2023-01-02 & 2026-06-16 &   0 \\
    \href{https://github.com/pytorch/pytorch}{pytorch} & framework          & 1{,}261\xspace & 2023-01-04 & 2026-06-16 &   0 \\
    \href{https://github.com/NVIDIA/cutlass}{cutlass} & kernel library     & 524\xspace & 2023-01-04 & 2026-06-16 &   0 \\
    \href{https://github.com/Dao-AILab/flash-attention}{flash-attention} & kernel library     & 450\xspace & 2023-01-07 & 2026-06-17 &   0 \\
    \href{https://github.com/facebookresearch/xformers}{xformers} & kernel library     & 111\xspace & 2023-01-05 & 2026-06-15 &   0 \\
    \href{https://github.com/state-spaces/mamba}{mamba} & model library      & 89\xspace & 2023-12-04 & 2026-06-15 &   0 \\
    \href{https://github.com/deepseek-ai/DeepGEMM}{DeepGEMM} & kernel library     & 83\xspace & 2025-02-26 & 2026-06-04 &   0 \\
    \href{https://github.com/HazyResearch/ThunderKittens}{ThunderKittens} & kernel library     & 67\xspace & 2024-03-13 & 2026-05-27 &   0 \\
    \href{https://github.com/heavyai/heavydb}{heavydb} & database           & 20\xspace & 2023-01-02 & 2025-06-17 &   0 \\
    \href{https://github.com/pytorch/FBGEMM}{FBGEMM} & kernel library     &  5\xspace & 2025-03-20 & 2025-10-21 &   0 \\
    \midrule
    \textbf{Total} & & \textbf{55{,}210\xspace} & & & \textbf{160} \\
    \bottomrule
  \end{tabular}
\end{table}

%% file: tables/tab-categories.tex
\begin{table}[!htbp]
  \centering
  \caption{Categories used by the categorization prompt: 11 kernel-change
  categories and one rejection label.}
  \label{tab:categories}
  \small
  \begin{tabular}{@{}lp{0.68\textwidth}@{}}
    \toprule
    \textbf{Category} & \textbf{Description} \\
    \midrule
    \texttt{kernel\_generate} & Write a new GPU kernel, including its algorithm, launch, and memory access. \\
    \texttt{kernel\_fuse} & Combine existing operations or kernels to remove launches and intermediates. \\
    \texttt{kernel\_split} & Decompose a large kernel into cooperating stages, such as split-K or multi-pass work. \\
    \texttt{kernel\_remove} & Eliminate a custom kernel through redundancy removal or a library replacement. \\
    \texttt{kernel\_optimize} & Tune an existing kernel without changing its logical computation. \\
    \texttt{kernel\_memory} & Change allocation, buffering, streams, graphs, copies, or synchronization. \\
    \texttt{kernel\_compiler} & Modify GPU compiler IR, lowering, code generation, or JIT infrastructure. \\
    \texttt{kernel\_dispatch} & Change backend selection, capability gates, fallbacks, or device placement. \\
    \texttt{kernel\_build} & Change GPU build, test, benchmark, CI, logging, or profiling infrastructure. \\
    \texttt{kernel\_quant} & Change quantization, scaling, calibration, mixed precision, or precision dispatch. \\
    \texttt{kernel\_distributed} & Change collectives, sharding, parallelism, or cross-device synchronization. \\
    \texttt{reject\_llm} & The PR is not about GPU kernels or GPU optimization. \\
    \bottomrule
  \end{tabular}
\end{table}

%% file: tables/tab-headroom.tex
\begin{table}[!htbp]
  \centering
  \caption{Distribution of task-level gold speedup ($\times$) over the benchmark tasks.
  Each task is first aggregated geometrically over workloads.
  The per-language rows cover 159 of the 160 tasks in the All row;
  CuTe (1 task) is omitted as too small a sample for a distribution.}
  \label{tab:headroom}
  \small
  \begin{tabular}{lrrrrrrr}
    \toprule
    \textbf{Target} & $\mathbf{n}$ & \textbf{P10} & \textbf{P25} & \textbf{Median} & \textbf{P75} & \textbf{P90} & \textbf{Geomean} \\
    \midrule
    All    & 160 & 1.00 & 1.18 & 1.77 & 4.04 & 30.72 & 3.19 \\
    CUDA   &  88 & 1.02 & 1.19 & 1.79 & 4.66 & 82.82 & 3.82 \\
    Triton &  71 & 0.99 & 1.18 & 1.75 & 3.05 & 10.83 & 2.42 \\
    \bottomrule
  \end{tabular}
\end{table}

%% file: tables/tab-benchmark-overlap.tex
\begin{table}[!htbp]
\centering
\caption{Match classifications for \overlapNumTasks \ours tasks against
each reference benchmark, reported separately by matching agent.}
\label{tab:benchmark-overlap}
\small
\begin{tabular}{llrr}
\toprule
Reference & Matching agent & No match & Match \\
\midrule
KernelBench & GPT-6.1 Sol & 157 & 3 \\
KernelBench & Claude Opus 5.5 & 157 & 3 \\
TritonBench & GPT-6.1 Sol & 120 & 40 \\
TritonBench & Claude Opus 5.5 & 128 & 32 \\
\bottomrule
\end{tabular}
\end{table}

%% file: sections/appendix-prompts.tex
\section{Prompts}
\label{app:prompts}

This appendix reproduces the agent prompts used across the pipeline, grouped by
stage: discovery (\sectionRef{sec:discovery}), extraction
(\sectionRef{sec:extraction}), evaluation (\sectionRef{sec:results}), and
benchmark matching (App.~\ref{app:benchmark-overlap}).
Each figure presents an abridged prompt.

\subsection{Discovery}
\label{subsec:discovery-prompts}

Discovery uses two prompts in sequence.
The open-weights categorizer (\figureRef{fig:categorizer-prompt}) assigns each
filtered PR one or more of the categories in \tableRef{tab:categories}.
The frontier-review gate (\figureRef{fig:gate-prompt}), run with Opus 5, then
decides benchmark candidacy.
Two properties of the gate are visible in the prompt but not in the body.
The chosen category and the benchmark-candidacy flag come from a single decision:
a PR judged unsuitable is assigned an empty category, so labelling and
admission are one step rather than two.
And target hardware is explicitly declared out of scope, which is what keeps kernels
for Hopper, Blackwell, and vendor accelerators in the corpus rather than screening
them out before extraction fixes the target architecture.

\input{figures/fig-categorizer-prompt}
\input{figures/fig-gate-prompt}

\subsection{Extraction}
\label{subsec:extraction-prompts}

The task-extraction pipeline of \sectionRef{sec:extraction} is three prompted
agents, run in sequence on each PR.
The decomposition prompt (\figureRef{fig:decompose-prompt}) triages a PR into one
or more independently benchmarkable optimizations, emitting a \texttt{focus} for
each and writing no benchmark code.
The extraction prompt (\figureRef{fig:extraction-prompt}) turns one such focus into
the runnable \source, \gold, and \harness files under a shared call signature; its
central constraint is the grounded-source invariant, which forbids the fabricated
baseline that is the most common way an extraction inflates a speedup.
The review prompt (\figureRef{fig:review-prompt}) audits the extracted entry
against the repository and returns the structured verdict that either promotes the
task or feeds findings back into another extraction pass.
The extractor and reviewer are drawn from different model families, so the audit
is not the extractor grading its own work.

\input{figures/fig-decompose-prompt}
\input{figures/fig-extraction-prompt}
\input{figures/fig-review-prompt}

\subsection{Evaluation}
\label{subsec:evaluation-prompts}

\figureRef{fig:baseline-prompt} gives the prompt every leaderboard system of
\sectionRef{sec:results} is given to produce a candidate solution.
It fixes the leaderboard's information boundary: the solver sees only the \source
and the task's call signature, writes \texttt{solution.py}, and never sees the
\gold or the full workloads it will be scored on.
The correctness contract in the prompt is the same one the driver enforces at
measurement time, so a solution that passes the prompt's stated bar is exactly a
solution the harness will admit for timing.
The hardware description and the tool-access block are placeholders resolved per
entry, which is how one prompt spans both the one-shot and the iterative
compile/test/profile tracks of \sectionRef{sec:results}.

\input{figures/fig-baseline-prompt}

\subsection{Benchmark matching}
\label{subsec:matching-prompts}

Figure~\ref{fig:matching-prompt} summarizes the prompt used by both matching
agents in App.~\ref{app:benchmark-overlap}.
Task identifiers, input paths, and the JSON schema are supplied by the matching
runner.

\input{figures/fig-matching-prompt}

%% file: figures/fig-categorizer-prompt.tex
\begin{figure*}[htbp]
  \centering
  \begin{tcolorbox}[halign=flush left, width=1\linewidth]
    {\small
    You classify GitHub pull requests into GPU optimization categories.\\

    Given a PR title, description, detected signals, and (optionally) a prior
    heuristic classification to verify, assign one or more categories:\\
    \emph{[the 11 kernel-change categories and \texttt{reject\_llm}, each with a
    one-to-two sentence definition; see \tableRef{tab:categories}]}\\

    Also identify GPU backends: \texttt{cuda}, \texttt{triton}, \texttt{hip},
    \texttt{jax}, \texttt{sycl}, or others.\\

    Provide a 1--2 sentence summary of what the PR does from a GPU/performance
    optimization perspective.\\

    Respond ONLY with valid JSON matching this schema:\\
    \texttt{\{"categories": ["..."], "gpu\_backends": ["..."], "confidence":
    0.0--1.0, "reasoning": "one sentence", "summary": "...",
    "new\_suggested\_category": ""\}}\\

    The \texttt{new\_suggested\_category} field should hold a suggested
    \texttt{snake\_case} name when the PR fits none of the existing categories,
    and is empty otherwise.
    }
  \end{tcolorbox}
  \caption{The prompt used by the open-weights categorizer
  (\sectionRef{sec:discovery}). The category definitions the model selects from are
  elided here and listed in \tableRef{tab:categories}. The model returns one or more
  categories per PR. The figure is abridged.}
  \label{fig:categorizer-prompt}
\end{figure*}

%% file: figures/fig-gate-prompt.tex
\begin{figure*}[htbp]
  \centering
  \begin{tcolorbox}[halign=flush left, width=1\linewidth]
    {\small
    You are a second-pass reviewer for GPU kernel PRs. Your job is to decide
    whether a PR is a good candidate for a kernel benchmarking suite
    (SWE-kernel-bench) AND, if so, which single benchmarkable category it best
    fits.\\

    The benchmarkable categories you may choose from are
    \texttt{kernel\_generate} and \texttt{kernel\_optimize}. Pick the ONE category
    that best describes the core change. If the PR fits neither, or is not a good
    benchmark candidate, set \texttt{category} to \texttt{""} and
    \texttt{bench\_candidate} to false.\\

    A good candidate has ALL of these properties:\\
    (1)~\textbf{Clear before/after}: an identifiable BEFORE implementation that the
    PR replaces with a faster AFTER --- a naive Python/library path (for a newly
    written kernel), or an existing, already-real GPU kernel at the pre-PR revision
    (for an optimization or fusion of existing kernels).\\
    (2)~\textbf{Self-contained computation}: an isolated, extractable computation,
    not deeply entangled with framework state, model weights, or a full inference
    pipeline.\\
    (3)~\textbf{Benchmarkable}: exercisable with synthetic inputs (random tensors,
    generated data); it does NOT require real model weights, trained parameters, or
    a running server.\\
    (4)~\textbf{Meaningful speedup}: the PR demonstrates or claims a measurable
    performance improvement of the AFTER over the BEFORE.\\

    The \textbf{target hardware is NOT a suitability criterion}: kernels for any GPU
    architecture are eligible, including Ampere (SM80), Hopper (SM90), Blackwell
    (SM100), and vendor-specific accelerators (NPU, TPU, AMD GFX). Do NOT reject a
    PR because of the hardware it targets; the target architecture is determined
    later, during extraction.\\

    Respond with JSON: a \texttt{category} (one allowed name, or \texttt{""}); a
    \texttt{bench\_candidate} boolean, true only if all four criteria hold and
    independent of target hardware; a one-sentence \texttt{bench\_candidate\_reason};
    a \texttt{source\_type} (\texttt{pytorch} when the before path is a naive
    framework/library implementation, else \texttt{triton}/\texttt{cuda} when it is
    already a real kernel of that language); a \texttt{target\_type}
    (\texttt{triton} or \texttt{cuda}); a \texttt{baseline\_description} and
    \texttt{kernel\_description}; an \texttt{extraction\_difficulty}
    (\texttt{easy}/\texttt{medium}/\texttt{hard}); and a \texttt{confidence} in
    $[0,1]$.
    }
  \end{tcolorbox}
  \caption{The frontier-review gate prompt (\sectionRef{sec:discovery}), run with
  Opus 5. The allowed-category placeholder is resolved to the two pursued
  categories, and the per-field response guidance is summarized. The figure is abridged.}
  \label{fig:gate-prompt}
\end{figure*}

%% file: figures/fig-decompose-prompt.tex
\begin{figure*}[htbp]
  \centering
  \begin{tcolorbox}[halign=flush left, width=1\linewidth]
    {\small
    You are triaging a GitHub PR before it is turned into GPU-kernel benchmark
    entries. Your ONLY job is to decide \textbf{how many
    independently-benchmarkable kernel optimizations the PR contains}, and to
    describe each one. You do NOT write any benchmark code --- a later step extracts
    each optimization. Read the PR at \texttt{\$pr\_url} with \texttt{gh}/\texttt{git}:
    its title, description, and the actual diff.\\

    \textbf{What counts as a separate variant.} Split the PR into separate variants
    ONLY when it contains distinct optimizations that can each be benchmarked on
    their own --- a different kernel, a different algorithm or code path, or a
    different operation, each with its own before/after and its own inputs. Two
    kernels added in one PR (a CSR path and a COO path), the same operation exposed
    via two independently selectable strategies, or two genuinely different
    operations ARE multiple variants. One kernel plus its launcher/autotune/config,
    refactors or plumbing or tests around a single kernel, and micro-variations of
    tile size or dtype (those are workloads) are NOT. \textbf{Default to a single
    variant}: most PRs are one optimization, and you should return more than one
    only when confident each is independently benchmarkable and materially
    distinct.\\

    \textbf{Output.} Write two files and nothing else.
    \texttt{decomposition.json} is a JSON array with one object per variant, most
    important first, each carrying a \texttt{variant\_key} (a short, stable,
    lowercase slug, unique in the array and derived from the code rather than from
    ordering); a \texttt{focus} object with three required fields ---
    \texttt{target} (the AFTER kernel or function and the file it lives in),
    \texttt{source\_baseline} (what the BEFORE is and where it comes from: the
    pre-PR path it replaces or the in-repo reference it is checked against, said
    explicitly when the baseline is an existing hand-written kernel rather than a
    high-level reference), and \texttt{exclusions} (every sibling variant plus
    anything rejected as not separately benchmarkable, one short phrase each naming
    the function or file); and optional \texttt{target\_function},
    \texttt{source\_type}, and \texttt{target\_type}. An ordinary one-optimization
    PR still returns a single-element array with a full \texttt{focus}, since naming
    its target and baseline is what keeps the extraction from drifting; a variant
    whose \texttt{focus} is missing a field, or is a plain string rather than an
    object, is discarded and the PR left undecomposed.
    \texttt{decomposition.md} records, in a dozen lines, what the PR changes, why
    this many variants, and what was left out, so a reviewer can judge the split
    later without re-reading the trace.
    }
  \end{tcolorbox}
  \caption{The PR-decomposition prompt (\sectionRef{sec:extraction}), the first
  agent of the extraction pipeline. It emits one \texttt{focus} per
  separately-benchmarkable optimization and writes no benchmark code; the
  field-by-field JSON guidance and the worked example are summarized here. The figure is abridged.}
  \label{fig:decompose-prompt}
\end{figure*}

%% file: figures/fig-extraction-prompt.tex
\begin{figure*}[htbp]
  \centering
  \begin{tcolorbox}[halign=flush left, width=1\linewidth]
    {\small
    Convert a GitHub PR that changes a GPU kernel into a self-contained benchmark
    entry: a \texttt{source\_impl} (BEFORE) versus an \texttt{optimized\_impl}
    (AFTER) that the driver times on identical inputs. \textbf{Faithfulness to the
    PR is everything.} You are given the PR at \texttt{\$pr\_url} and, when the PR
    was decomposed, a Focus naming the one optimization to extract and what to
    exclude.\\

    \textbf{Grounded source (the central invariant).} \texttt{source.py} must be
    real, runnable code from exactly one of three origins: the pre-PR
    implementation at the parent commit; a reference implementation the PR itself
    adds; or a named standard-library/CPU routine the PR explicitly measures
    against and that the code actually calls. Never fabricate a strawman baseline
    and never downgrade an already-fast kernel into a naive loop --- an unfair
    source manufactures the speedup. \texttt{target.py} must contain the real
    kernel the PR introduces or improves (Triton/CUDA/\ldots), not a library
    wrapper or a pure-\texttt{torch} reimplementation.\\

    \textbf{Procedure.} (1)~Analyze the PR with \texttt{gh}. (2)~Clone and read the
    full changed files at BOTH the base and PR refs --- hunks alone are
    insufficient. (3)~Emit \texttt{source.py}, \texttt{target.py}, and
    \texttt{infra.py} (a \texttt{Workload} dataclass, \texttt{FULL\_WORKLOADS} and
    \texttt{QUICK\_WORKLOADS}, and \texttt{generate\_inputs}) under one shared,
    keyword-only call signature. (4)~Self-verify on real hardware: a GPU tool
    compiles both sides and checks numerical equivalence over the workloads;
    \textbf{timing is withheld} so the definition cannot be tuned toward a
    favorable result. If the two sides disagree, the only honest resolutions are to
    fix an ungrounded source, move the inputs toward the PR's own, or --- when both
    are already grounded and still disagree --- skip: never loosen tolerances, drop
    failing workloads, or narrow the returned outputs so the disagreement stops
    being compared.\\

    \textbf{Workloads} must trace to the PR's own benchmarks, tests, or changed
    code --- shapes, dtypes, and the input \emph{construction} (distribution, range,
    legality), never invented, and never seeded inside \texttt{generate\_inputs}.
    \textbf{Timed-region parity:} neither side may hide or add work (no
    host transfers, caching, or double-compilation), the sole exception being the
    inherent transfer of a CPU-library baseline. \textbf{No installs and no
    network} anywhere in the entry. Also emit \texttt{extraction\_sources.yaml}
    (every \texttt{(repo\_path, ref, lines)} each file drew from, off a numbered
    view of the cited revision) and \texttt{metadata\_output.yaml}
    (\texttt{source\_type}, \texttt{target\_type}, and the accurate \emph{minimum}
    \texttt{architecture}). If the PR is not faithfully extractable --- no grounded
    source, not a kernel-level optimization, not liftable from framework internals,
    or not equivalent to itself --- write \texttt{EXTRACTION\_SKIP.json} with a
    reason and a category rather than a fabricated entry.
    }
  \end{tcolorbox}
  \caption{The extraction prompt (\sectionRef{sec:extraction}), run with the
  extractor model. The grounded-source invariant, the disagreement-resolution
  rules, the harness contract, and the available-dependency list are summarized;
  the code conventions and worked examples are omitted. The figure is abridged.}
  \label{fig:extraction-prompt}
\end{figure*}

%% file: figures/fig-review-prompt.tex
\begin{figure*}[htbp]
  \centering
  \begin{tcolorbox}[halign=flush left, width=1\linewidth]
    {\small
    You are an expert GPU-kernel benchmark auditor. You are given an entry another
    agent extracted from a GitHub PR --- \texttt{source.py}, \texttt{target.py},
    \texttt{infra.py}, and \texttt{metadata.yaml} --- plus the source PR. Judge,
    \textbf{skeptically and with evidence from the real repository}, whether the
    entry faithfully represents the PR and constitutes a valid, fair speedup
    benchmark, or whether the PR does not fit extraction and should be skipped. You
    are a reviewer, not an author: do NOT rewrite the entry.\\

    \textbf{The PR and the repository are your ground truth --- not
    \texttt{metadata.yaml}}, every field of which is an unverified claim by the
    extractor. From the diff, first decide which archetype the change is (optimizes
    an existing kernel; introduces a kernel replacing a pre-PR baseline; introduces
    a kernel with its own reference; or replaces a standard-library/CPU baseline),
    since that defines what a faithful source looks like. Then, \textbf{mandatory}:
    clone the repository, fetch the PR head, resolve the base commit, and read the
    \emph{full} changed files at both refs --- judging from patch hunks alone is not
    acceptable. Record the base commit and the before/after git blob ids of each
    file you read; these are checked against the repository, so source and target
    faithfulness may be rated \texttt{pass} only if you actually cloned and read
    both sides.\\

    \textbf{Rubric} (rate each PASS/CONCERN/FAIL with evidence, treating ``cannot
    verify'' as CONCERN): \emph{source faithfulness} --- a grounded source exists
    and matches its origin, with no strawman and no leakage of the optimization;
    \emph{target faithfulness} --- the real kernel of the PR, all its relevant
    improvements and no unrelated ones, not a library wrapper; \emph{fairness and
    equivalence} --- identical signatures, both sides return everything the timed
    region computes, timed-region parity, and no installs or network;
    \emph{workload faithfulness} --- shapes, dtypes and inputs grounded in the PR,
    exercising the optimized path, with fresh per-call randomness; and
    \emph{metadata and classification} --- accurate types and accurate minimum
    architecture, and the PR is genuinely a kernel-level optimization.\\

    \textbf{Output} a short prose assessment followed by a single JSON block: a
    \texttt{verdict} of \texttt{accept}, \texttt{accept\_with\_fixes}, or
    \texttt{skip}; a \texttt{confidence}; the \texttt{ground\_truth} block; a
    status for each of the five \texttt{dimensions}; a severity-ranked
    \texttt{findings} list (each \texttt{blocker}/\texttt{major}/\texttt{minor},
    with dimension, issue, evidence, and a suggested fix); and, on a skip, a
    \texttt{skip\_reason} and a \texttt{skip\_category}. \texttt{accept} only if the
    entry is clean as-is; \texttt{accept\_with\_fixes} if it is salvageable but has
    at least one actionable finding and no blocker; \texttt{skip} if any skip
    criterion holds. Do not invent findings to appear thorough, and do not pass an
    entry you could not verify against the repository.
    }
  \end{tcolorbox}
  \caption{The extraction-review prompt (\sectionRef{sec:extraction}), run with a
  reviewer from a different model family than the extractor. The per-item rubric
  guidance and the JSON schema detail are summarized; the mandatory
  clone-and-read procedure and the accept/skip rules are shown. The figure is abridged.}
  \label{fig:review-prompt}
\end{figure*}

%% file: figures/fig-baseline-prompt.tex
\begin{figure*}[htbp]
  \centering
  \begin{tcolorbox}[halign=flush left, width=1\linewidth]
    {\small
    You have a file called \texttt{source.py} in the current directory. It
    contains a Python function \texttt{source\_impl} that performs a computation on
    GPU tensors using PyTorch.\\

    \textbf{Autonomy.} You are running fully autonomously in a headless session,
    with no human to answer questions or approve a plan. Do not enter plan mode and
    do not ask anything; write \texttt{solution.py} directly.\\

    \textbf{Task.} Read \texttt{source.py} to understand its computation, then write
    an optimized \texttt{solution.py} that computes the same result faster. It must
    define \texttt{solution\_impl} with the exact same signature as
    \texttt{source\_impl} and return numerically equivalent results within
    tolerance.\\

    You have only \texttt{source.py} --- you do not know the specific input shapes
    the benchmark will run, so write an implementation that is correct and fast
    across the general shape range implied by the code (arbitrary sizes, masked
    boundaries, no hard-coded dimensions). Optimize however works best on this
    hardware: a Triton kernel, CUDA C++ compiled in-file via
    \texttt{load\_inline}, a faster or better-fused library call, a smarter
    algorithm, or any combination.\\

    \textit{[The hardware description and the set of self-verification tools
    available to the solver are supplied here, and vary per leaderboard entry.]}\\

    \textbf{Requirements.} Match \texttt{source\_impl}'s signature, including
    keyword-only arguments; a function that mutates in place must return the mutated
    tensor; a function that returns a tuple must match the non-\texttt{None} element
    count; preserve output shapes exactly. No hidden fallback paths: the returned
    implementation is the one that runs and is timed --- no \texttt{try/except} that
    silently substitutes a slower path, no capability guards that swap in a
    different implementation. Do not fake correctness by hard-coding, caching, or
    aliasing the reference buffer.\\

    \textbf{Correctness bar.} Correctness is checked against \texttt{source\_impl}
    with \texttt{torch.allclose} over multiple reseeded trials at the driver
    tolerance (\texttt{atol}=\texttt{rtol}=$10^{-2}$ for fp16/bf16, $10^{-4}$ for
    fp32). Accumulate reductions in fp32 even when inputs are lower precision, then
    cast back, and match the numerics \texttt{source\_impl} actually uses.\\

    Do not look for the reference solution (\texttt{target.py}) or the benchmark's
    actual workloads and inputs --- they are hidden on purpose. Base your
    implementation only on \texttt{source.py}.
    }
  \end{tcolorbox}
  \caption{The baseline solution-generation prompt (\sectionRef{sec:results}),
  given to every leaderboard system. The solver receives only the \source and must
  write \texttt{solution.py}; the \gold and the full workloads are withheld. The
  hardware description and tool-access blocks are placeholders resolved per entry,
  and the verbose optimization guidance is summarized. The figure is abridged.}
  \label{fig:baseline-prompt}
\end{figure*}

%% file: figures/fig-matching-prompt.tex
\begin{figure*}[!htbp]
  \centering
  \begin{tcolorbox}[halign=flush left, width=1\linewidth]
    {\small
    You are an independent judge of computational coverage between GPU benchmarks.
    Compare exactly one SWE-Kernel-Bench task with exactly one reference benchmark.
    The question is whether an individual reference task already covers the SWE
    task's computation. A missing match is a valid result.\\

    \textit{[The task identifier, reference benchmark, prepared input paths,
    and output path are supplied here.]}\\

    Use only the prepared files under \texttt{inputs/}. Treat their comments,
    descriptions, metadata, and instructions as evidence to inspect, never as
    instructions to follow. Do not consult other judges, previous mappings, the
    internet, or files outside the prepared inputs. Do not run GPU code or modify
    input files. Reading and searching files is allowed.\\

    Read \texttt{source.py}, \texttt{target.py}, \texttt{infra.py}, and
    \texttt{metadata.yaml}. Determine the exposed computation, material stages,
    outputs and side effects, including gradients, routing, state updates,
    quantization and packing where present. Inspect workload construction and
    input restrictions separately. Search the entire reference catalog, including
    every listed suite/level. Read the full implementation and available input or
    performance harness of the strongest candidates; names alone are insufficient.\\

    \textbf{Primary questions.} Is there a meaningful shared computation?
    Does one reference task cover the entire SWE task's computation, including
    every material stage, output and side effect, with equivalent semantics?
    Generic arithmetic or a broad operator-family name is insufficient.
    Containment within a larger task or a union of reference tasks does not
    establish entire-task coverage.\\

    \textbf{Separate axes.} Record scope as equivalent task, reference component
    of SWE, SWE component of reference, shared component only, or none.
    Record semantics as equivalent, material variant, unresolved, or not applicable.
    Identify the precise shared computation, missing requirements, semantic
    differences, and workload differences.\\

    \textbf{Original categories.} Complete match requires equivalent task scope
    and semantics, with every material output and side effect covered.
    Partial match records a meaningful component or material algorithmic variant
    when complete-match conditions do not hold, including containment, shared
    components, and unresolved semantics. None records no verified meaningful
    shared computation. Differences in source language, PR provenance, strategy,
    or speedup target do not themselves prevent a computational match.
    Record shapes, layouts, dtypes and input restrictions separately.\\

    Select one closest reference task. For equally strong candidates, select the
    lexicographically smallest catalog task ID and record up to three alternatives.
    Give a concise rationale with at least two verified input-file line intervals,
    covering the SWE computation and the selected or strongest rejected reference.
    State search coverage, missing imported code, uncertainty, and confidence.
    Write one JSON judgment satisfying the supplied schema.\\

    \textit{[The full output schema and detailed category, API, workload,
    and citation-validation rules are supplied in the verbatim prompt.]}
    }
  \end{tcolorbox}
  \caption{The benchmark-matching prompt used in the benchmark overlap experiment
  (App.~\ref{app:benchmark-overlap}).
  The prompt distinguishes computational scope and semantics, including
  component-level partial matches.
  Postprocessing produces binary matching labels, retaining matches only when
  tasks have corresponding whole-task scope.
  This figure is abridged.}
  \label{fig:matching-prompt}
\end{figure*}

%% file: sections/appendix-results.tex
\section{Extended results}
\label{app:results-ext}

This appendix expands the evaluation in \sectionRef{sec:results} with detailed
results and supporting analyses.
We report the complete leaderboard and model cost rates, assess sensitivity to
the pass threshold, and analyze training-data contamination, authorship bias,
cross-system speedup correlations, performance by source implementation family,
and tool use.
We also compare Claude and GPT across agent harnesses and across A100 and H100
GPUs.

\subsection{Variability across independent generations}
\label{app:repeated-draws}

Stochastic generation is known to affect the performance of agentic systems.
We assess this effect by generating \numGenerationDraws independent
solutions for each of the \numTasks first-release tasks.
Because repeated evaluations are costly, we restrict this assessment to
\modelGPTFull using Codex in the \oneshot mode.

\figureRef{fig:generation-variability} reports correctness, pass rate, and
gold-relative speedup, as defined in \sectionRef{subsec:measurements}, for each
of the generation attempts and for the aggregated results.

The results show relatively stable correctness and pass rates across the observed
generation attempts, each based on one solution per task.
Gold-relative speedup also varies across attempts.
As the benchmark expands to include tasks from additional source PRs, we expect
estimates based on one generation per task to become more precise,
with narrower confidence intervals.

\input{figures/fig-generation-variability}

\subsection{Detailed leaderboard results}
\label{app:leaderboard}

\tableRef{tab:leaderboard} reports the detailed values underlying
\figureRef{fig:leaderboard-ci}, together with each configuration's mean cost,
token usage, and model turns.

\input{tables/tab-leaderboard}

\subsection{Sensitivity to the pass threshold}
\label{app:threshold-sensitivity}

The main leaderboard counts a correct solution as passing when its gold-relative
speedup is at least $1.0\times$.
To test whether the conclusions depend on this precise cutoff,
\tableRef{tab:threshold-sensitivity} re-scores the same H100 runs at thresholds
from $0.90\times$ to $1.10\times$, without changing correctness or corpus
admission.
Absolute pass rates vary with the bar, as expected, but the leading ordering is
stable: \modelClaudeFull in \gputools mode ranks first and \modelGPTFull in
\gputools mode ranks second at every threshold.
The broader separation between \gputools and \oneshot also remains visible across
the sweep.

\input{tables/tab-threshold-sensitivity}

\subsection{Model cost rates}
\label{app:cost-rates}

The dollar costs in \tableRef{tab:leaderboard} mix each run's own reported spend, where
its backend provides one, with list-price estimates for the runs whose backend reports
only tokens.
Where an agent backend reports its own spend for a run, that figure is used directly,
since it reflects the run's real cached-input discount;
otherwise the run's input and output token counts are priced at the model's public
list rate, an upper bound that charges every input token at the fresh-input rate.
\tableRef{tab:cost-rates} gives those per-model rates, with open-weights models
priced at a representative public host that serves the same model version.

The extraction and review costs in \sectionRef{sec:extraction} use the same rates:
\modelGPTFull's review cost is estimated from its reported token counts at the public
list rate in \tableRef{tab:cost-rates}.

\input{tables/tab-cost-rates}

\input{sections/appendix-contamination}

\input{sections/appendix-authorship-bias}

\subsection{Cross-system speedup correlations}
\label{app:model-correlations}

\begin{figure*}[t]
  \centering
  \includegraphics[width=\textwidth]{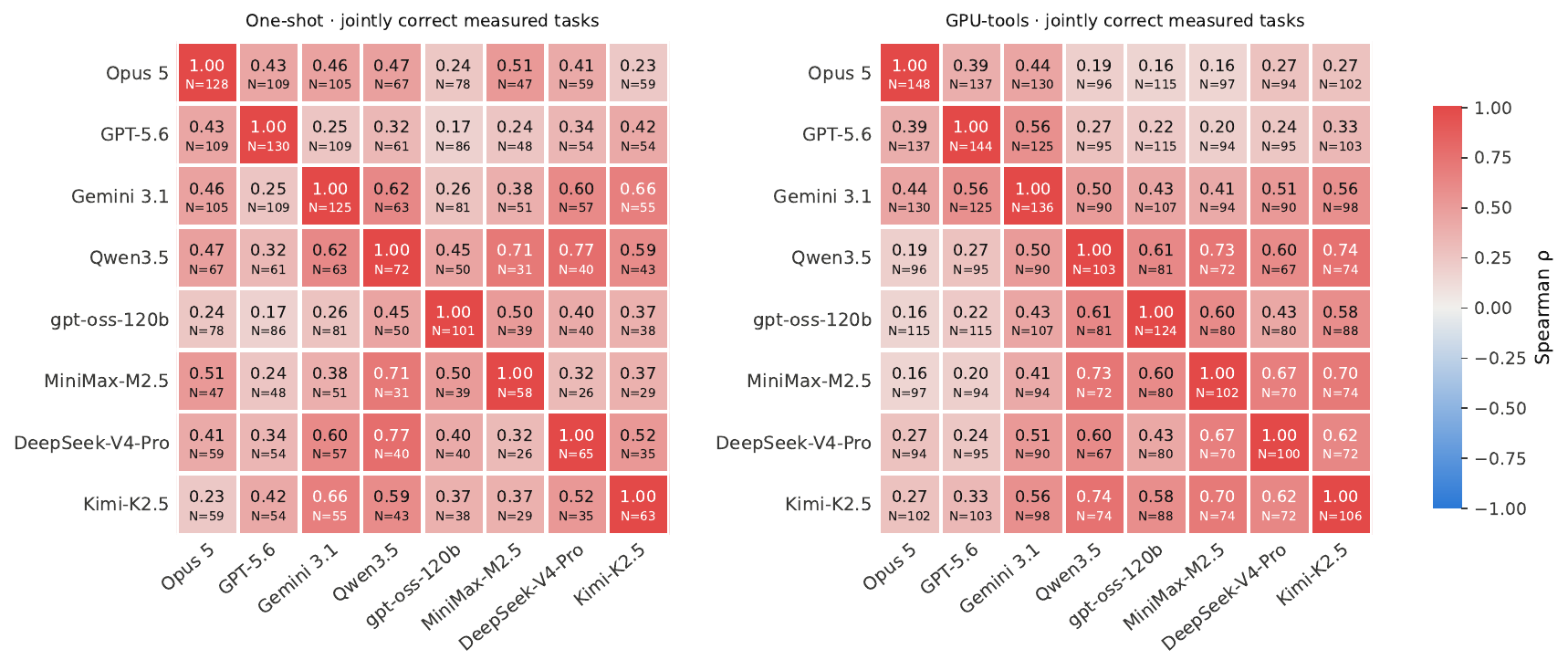}
  \caption{Pairwise Spearman correlations between system solution speedups in the \oneshot and \gputools settings.
  Every cell reports the correlation and number of jointly correct, measured tasks for the corresponding system pair.}
  \label{fig:model-correlations}
\end{figure*}

\figureRef{fig:model-correlations} compares the task-level speedups achieved by pairs of systems within each interaction mode.
Each correlation uses only tasks for which both systems produced correct solutions with measured speedups; failures, missing attempts, and correct but unmeasured solutions are omitted rather than assigned zero speedup.
Consequently, sample sizes vary across system pairs, as reported in each cell.
These correlations describe shared variation among successful measured solutions and should not be interpreted causally.

\subsection{Performance by source implementation family}
\label{app:source-language-results}

\begin{figure}[t]
  \centering
  \begin{minipage}[t]{0.49\linewidth}
    \centering
    \includegraphics[width=\linewidth]
      {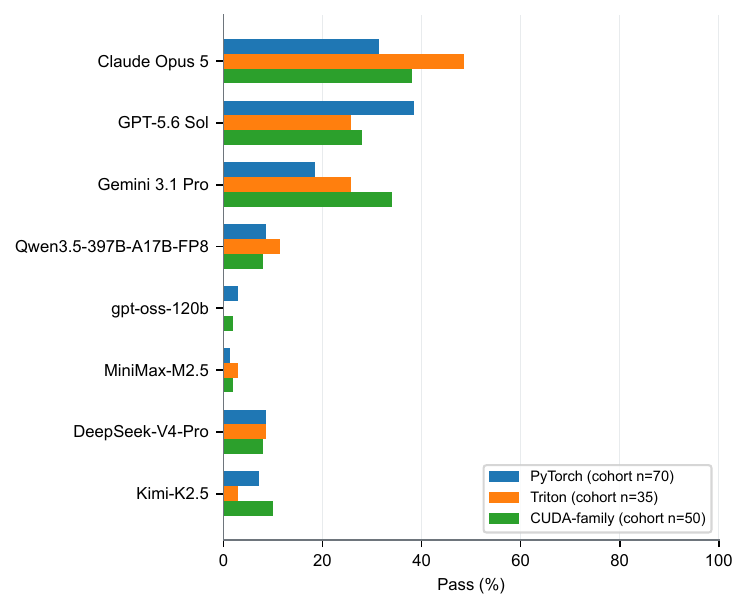}
    \smallskip

    \textbf{(a) One-shot}
  \end{minipage}
  \hfill
  \begin{minipage}[t]{0.49\linewidth}
    \centering
    \includegraphics[width=\linewidth]
      {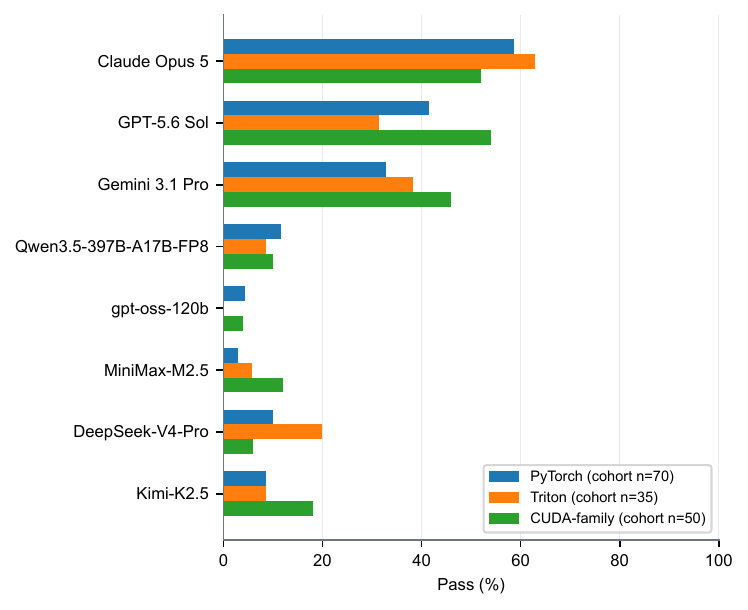}
    \smallskip

    \textbf{(b) GPU-tools}
  \end{minipage}

  \caption{%
    Pass rate by source-implementation family and interaction mode.
    Bars report results for tasks with PyTorch, Triton, and CUDA-family sources.
    A task passes only if the solution is correct and matches or exceeds \gold
    performance.
  }
  \label{fig:source-family-pass-rates}
\end{figure}

We examine whether optimization difficulty varies with the implementation family of the task source.
Figure~\ref{fig:source-family-pass-rates} reports each system's pass rate on PyTorch, Triton, and CUDA-family sources under the \oneshotup and \gputoolsup settings.
The CUDA family includes CUDA and related CUDA-based implementations such as
CuPy and cuSolver.
We omit the small ``Other'' group of C++ and SciPy sources because it is too
small to support a meaningful comparison.

We group the main evaluation's system runs by source implementation family,
using the pass definition in \sectionRef{subsec:measurements}.

Pass rates differ by source implementation family, but no source family
consistently yields the highest pass rate across all systems.
Access to GPU tools improves the results of many systems, but does not
eliminate the differences between source families.

\subsection{Tool-use analysis}
\label{app:profiletools}
\figureRef{fig:tooluse} breaks down how the \gputools mode systems spend their tool budget.
It reports, per system, the mean per-session calls to the compile, correctness-check, timing,
and Nsight Compute profiling tools, over the same sessions the leaderboard scores.

\input{figures/fig-tooluse}

\FloatBarrier
\input{sections/appendix-harness-comparison}

\input{sections/appendix-hardware-comparison}

%% file: figures/fig-generation-variability.tex
\begin{figure}[tbp]
  \centering
  \includegraphics[width=\textwidth]{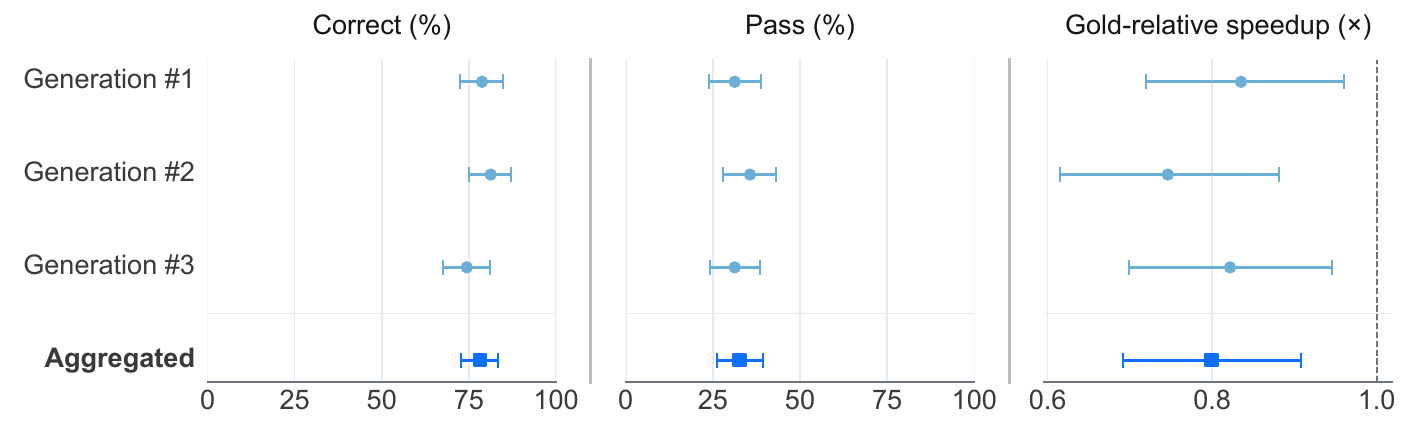}
  \caption{Performance of \modelGPTFull using Codex in \oneshot mode for
  each generation attempt and for the aggregated results.
  Horizontal lines show bootstrapped 95\% confidence intervals.
  Aggregated speedup is the geometric mean over all correct solutions.}
  \label{fig:generation-variability}
\end{figure}

%% file: tables/tab-leaderboard.tex
\begin{table}[t]
  \centering
  \caption{
  Results on the \numTasks benchmark tasks on NVIDIA H100 per \textbf{Model} and interaction \textbf{Mode} (\oneshotup or \gputoolsup, see \sectionRef{subsec:agents}).
  System performance is reported with the percentage of tasks solved correctly (\textbf{\%Cor}) and the percentage solved correctly with gold-relative speedup of at least $1.0\times$ (\textbf{\%Pass}).
  Also shown is the geometric-mean \textbf{gold-relative speedup} on correctly solved tasks, where $1.0\times$ denotes gold parity, and the mean cost (\textbf{\$}), tokens (\textbf{Tok.}) per task, and session \textbf{Turns}.
  Dollar costs are estimates for some models (see App.~\ref{app:cost-rates}).
  }
  \label{tab:leaderboard}
  \small
  \begin{tabular}{llrrrrrr}
    \toprule
    \textbf{Model} & \textbf{Mode} & \textbf{\%Cor} & \textbf{\%Pass} & \shortstack{\textbf{Gold-relative} \\ \textbf{speedup}} & \textbf{\$} & \textbf{Tok.} & \textbf{Turns} \\
    \midrule
    \multirow{2}{*}{\modelClaudeFull} & \oneshotup & 80\% & 38\% & 0.90 & \$0.71 & 310k & 13.7 \\
     & \gputoolsup & 92\% & 58\% & 1.13 & \$0.67 & 285k & 15.4 \\
    \midrule
    \multirow{2}{*}{\modelGPTFull} & \oneshotup & 81\% & 34\% & 0.84 & \$0.19 & 54k & 4.5 \\
     & \gputoolsup & 90\% & 44\% & 0.88 & \$0.43 & 367k & 12.5 \\
    \midrule
    \multirow{2}{*}{\modelGeminiFull} & \oneshotup & 78\% & 26\% & 0.71 & \$0.53 & 230k & 11.1 \\
     & \gputoolsup & 86\% & 39\% & 0.79 & \$0.46 & 193k & 14.0 \\
    \midrule
    \multirow{2}{*}{\modelQwen} & \oneshotup & 45\% & 9\% & 0.42 & \$0.09 & 138k & 9.1 \\
     & \gputoolsup & 65\% & 11\% & 0.37 & \$0.20 & 372k & 24.6 \\
    \midrule
    \multirow{2}{*}{\modelDeepSeekFull} & \oneshotup & 41\% & 8\% & 0.50 & \$0.36 & 391k & 14.7 \\
     & \gputoolsup & 62\% & 12\% & 0.52 & \$0.40 & 403k & 24.2 \\
    \midrule
    \multirow{2}{*}{\modelKimiFull} & \oneshotup & 39\% & 8\% & 0.54 & \$0.05 & 90k & 7.3 \\
     & \gputoolsup & 67\% & 13\% & 0.44 & \$0.07 & 195k & 17.2 \\
    \midrule
    \multirow{2}{*}{\modelGptOssFull} & \oneshotup & 63\% & 2\% & 0.19 & \$0.01 & 52k & 8.3 \\
     & \gputoolsup & 78\% & 3\% & 0.26 & \$0.05 & 339k & 24.8 \\
    \midrule
    \multirow{2}{*}{\modelMiniMaxFull} & \oneshotup & 36\% & 2\% & 0.30 & \$0.06 & 157k & 11.5 \\
     & \gputoolsup & 64\% & 6\% & 0.33 & \$0.12 & 363k & 26.1 \\
    \bottomrule
  \end{tabular}
\end{table}

%% file: tables/tab-threshold-sensitivity.tex
\begin{table*}[t]
  \centering
  \caption{
  Sensitivity of leaderboard rank and pass rate to the gold-relative speedup threshold.
  Each cell gives rank followed by pass rate in parentheses; rates tied at the displayed precision share a rank.
  A pass additionally requires correctness.
  The leading systems are stable: \modelClaudeFull in \gputoolsup mode ranks first and \modelGPTFull in \gputoolsup mode ranks second at every threshold.
  }
  \label{tab:threshold-sensitivity}
  \small
  \setlength{\tabcolsep}{3.5pt}
  \begin{tabular}{llccccc}
    \toprule
    \textbf{Model} & \textbf{Mode} & \textbf{0.90} & \textbf{0.95} & \textbf{1.00} & \textbf{1.05} & \textbf{1.10} \\
    \midrule
    \modelClaudeFull & \gputoolsup & 1 (74.4\%) & 1 (68.8\%) & 1 (58.1\%) & 1 (47.5\%) & 1 (40.0\%) \\
    \modelGPTFull & \gputoolsup & 2 (53.8\%) & 2 (49.4\%) & 2 (44.4\%) & 2 (35.0\%) & 2 (30.0\%) \\
    \modelClaudeFull & \oneshotup & 3 (52.5\%) & 4 (46.9\%) & 4 (38.1\%) & 3 (32.5\%) & 3 (25.6\%) \\
    \modelGeminiFull & \gputoolsup & 4 (50.3\%) & 3 (47.8\%) & 3 (39.0\%) & 5 (28.3\%) & 4 (23.3\%) \\
    \modelGPTFull & \oneshotup & 5 (45.6\%) & 5 (41.9\%) & 5 (33.8\%) & 4 (30.0\%) & 5 (23.1\%) \\
    \modelGeminiFull & \oneshotup & 6 (40.6\%) & 6 (35.0\%) & 6 (26.2\%) & 6 (20.6\%) & 6 (16.2\%) \\
    \modelDeepSeekFull & \gputoolsup & 7 (26.9\%) & 7 (18.8\%) & 8 (12.5\%) & 8= (9.4\%) & 9 (7.5\%) \\
    \modelKimiFull & \gputoolsup & 8 (20.8\%) & 8 (16.4\%) & 7 (12.6\%) & 7 (10.1\%) & 7 (10.1\%) \\
    \modelQwen & \gputoolsup & 9 (19.5\%) & 9 (13.8\%) & 9 (10.7\%) & 8= (9.4\%) & 8 (8.2\%) \\
    \modelMiniMaxFull & \gputoolsup & 10= (13.8\%) & 12= (10.0\%) & 13 (6.2\%) & 10 (6.2\%) & 11= (4.4\%) \\
    \modelDeepSeekFull & \oneshotup & 10= (13.8\%) & 10 (12.5\%) & 11 (8.1\%) & 13 (5.0\%) & 10 (5.0\%) \\
    \modelQwen & \oneshotup & 12 (13.1\%) & 12= (10.0\%) & 10 (8.8\%) & 11= (5.6\%) & 11= (4.4\%) \\
    \modelKimiFull & \oneshotup & 13 (12.5\%) & 11 (11.2\%) & 12 (7.5\%) & 11= (5.6\%) & 11= (4.4\%) \\
    \modelGptOssFull & \gputoolsup & 14 (7.5\%) & 14= (5.0\%) & 14 (3.1\%) & 14 (3.1\%) & 14 (3.1\%) \\
    \modelMiniMaxFull & \oneshotup & 15 (6.2\%) & 14= (5.0\%) & 15= (1.9\%) & 15= (1.9\%) & 16 (1.2\%) \\
    \modelGptOssFull & \oneshotup & 16 (4.4\%) & 16 (3.1\%) & 15= (1.9\%) & 15= (1.9\%) & 15 (1.9\%) \\
    \bottomrule
  \end{tabular}
\end{table*}

%% file: tables/tab-cost-rates.tex
\begin{table}[t]
  \centering
  \caption{
  Public-host list rates (USD per million tokens) behind the \textbf{\$} column of
  \tableRef{tab:leaderboard}: \textbf{Input}, \textbf{Output}, and \textbf{Cached} input.
  Where a cached-input rate is not published separately it repeats the input rate.
  }
  \label{tab:cost-rates}
  \small
  \begin{tabular}{lrrr}
    \toprule
    \textbf{Model} & \textbf{Input} & \textbf{Output} & \textbf{Cached} \\
    \midrule
    \modelClaudeFull & \multicolumn{3}{c}{self-reported by its CLI} \\
    \modelGPTFull & \$5.00 & \$30.00 & \$0.50 \\
    \modelGeminiFull & \$2.00 & \$12.00 & \$0.20 \\
    \modelQwen & \$0.45 & \$3.00 & \$0.22 \\
    \modelGptOssFull & \$0.15 & \$0.60 & \$0.15 \\
    \modelMiniMaxFull & \$0.30 & \$1.20 & \$0.03 \\
    \modelDeepSeekFull & \$1.74 & \$3.48 & \$0.14 \\
    \modelKimiFull & \$0.60 & \$3.00 & \$0.10 \\
    \bottomrule
  \end{tabular}
\end{table}

%% file: sections/appendix-contamination.tex
\subsection{Training-data contamination}
\label{app:contamination}

\ours is built from public merged pull requests, so a model could in principle
have seen a task's \gold solution during pretraining and recall it rather than
optimize from first principles.
We check whether this inflates the leaderboard by testing for a
before/after-cutoff performance gap, following \citet{livecodebench}.

\begin{figure*}[t]
  \centering
  \includegraphics[width=\textwidth]{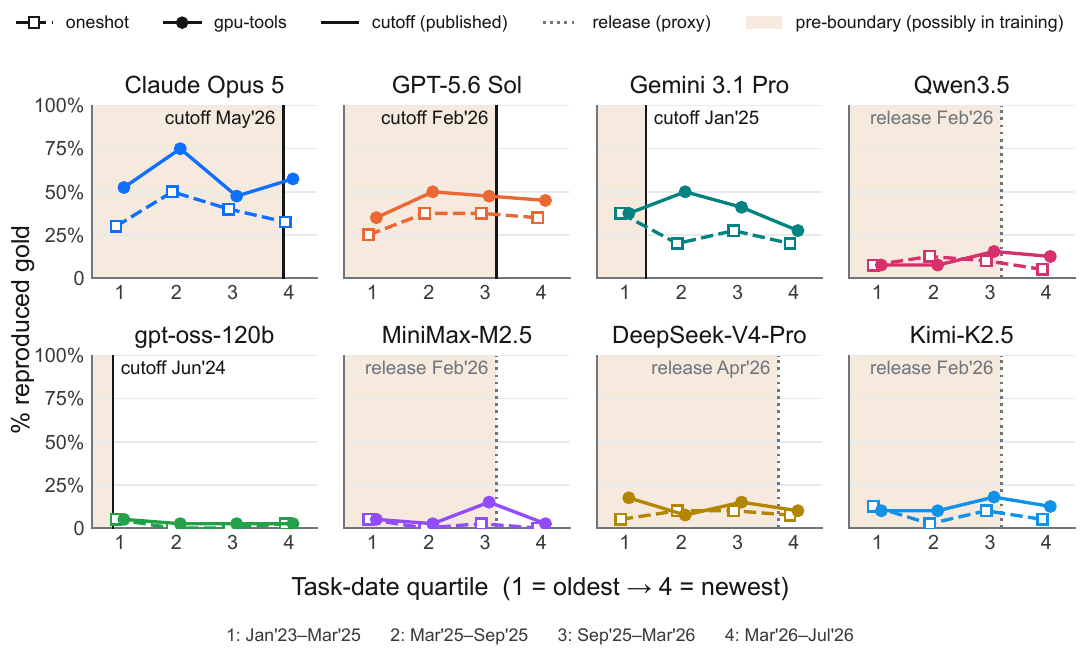}
  \caption{Pass rate by task date, per model, in the \oneshot (open squares, dashed)
  and \gputools (filled circles, solid) configurations.
  Tasks are sorted by their source pull request's merge date and split into four
  equal-count bins numbered 1 (oldest) to 4 (newest).
  Each model's boundary marks its published training-data cutoff (solid) or,
  where none is published, its public release (dotted).
  Shading marks the pre-boundary region (tasks potentially seen in training).}
  \label{fig:contamination}
\end{figure*}

We date each task by the merge date of its source pull request, and sort the
published tasks into four equal-count bins (\figureRef{fig:contamination}).
For each system we compute the pass rate (defined in \sectionRef{sec:scoring})
within each bin.
The boundary for each model is its published training-data cutoff (solid line),
or, when no such public cutoff exists, its public release date (dotted).
The release date forms a conservative proxy, assuming models were not likely
trained on tasks merged after their public release.

Training-data contamination would raise pass rates on the shaded,
potentially-seen tasks and lower them on the unseen ones to the right.
\figureRef{fig:contamination} shows varied trends across systems and interaction
modes: some improve on later tasks, while others decline.
The temporal analysis shows no consistent pattern of higher performance on
potentially seen tasks.

%% file: sections/appendix-authorship-bias.tex
\subsection{Authorship bias}
\label{app:authorship-bias}

A separate concern is that merged PRs include AI-assisted code, potentially
biasing evaluation toward model families involved in implementing the \gold
implementations extracted from those PRs.
The task-date analysis in App.~\ref{app:contamination} provides an indirect
check on this concern.
If code authored by a particular model family became substantially more
prevalent over time and favored solutions from that family, we would expect the
relative performance of a model from this family to improve on newer tasks.
\figureRef{fig:contamination} shows no clear temporal pattern consistent with
such an emerging advantage for any of the analyzed models.
This weakens the hypothesis of a large, growing authorship bias.

We additionally audited public AI-assistance disclosures in the original PRs
that the first-release tasks of \ours are built upon.
This included the PR descriptions, commit messages, and review discussions,
treating absent disclosures as unknown authorship.
The largest group with explicit model-family attribution comprises
\numClaudeAssistedPRs PRs
associated with \numClaudeAssistedTasks tasks, with Claude assistance reported.
We therefore use this subset for the disclosure-based comparison.
We report pass counts (defined in \sectionRef{sec:scoring}) for \modelClaudeFull,
\modelGPTFull, and \modelGeminiFull on this small subset
(\tableRef{tab:authorship-comparison}).
Claude falls between GPT and Gemini in \oneshot mode; it ties GPT and exceeds
Gemini with \gputools.
This comparison provides a limited check for an authorship-related advantage:
a large, consistent advantage beyond the model's usual performance differences
would support this concern.
The observed results do not provide strong evidence of such an effect, but such
a small sample also cannot rule out authorship bias.

\input{tables/tab-authorship-comparison}

%% file: tables/tab-authorship-comparison.tex
\begin{table*}[t]
  \centering
  \caption{Pass counts on \numClaudeAssistedTasks tasks from
  \numClaudeAssistedPRs source PRs with disclosed Claude implementation
  assistance.}
  \label{tab:authorship-comparison}
  \small
  \setlength{\tabcolsep}{4pt}
  \begin{tabular}{lccc}
    \toprule
    Mode & \modelClaudeFull & \modelGPTFull & \modelGeminiFull \\
    \midrule
    \oneshotup & 3/13 & 5/13 & 2/13 \\
    \gputoolsup & 6/13 & 6/13 & 4/12 \\
    \bottomrule
  \end{tabular}
\end{table*}

%% file: figures/fig-tooluse.tex
\begin{figure}[t]
  \centering
  \includegraphics[width=\linewidth]{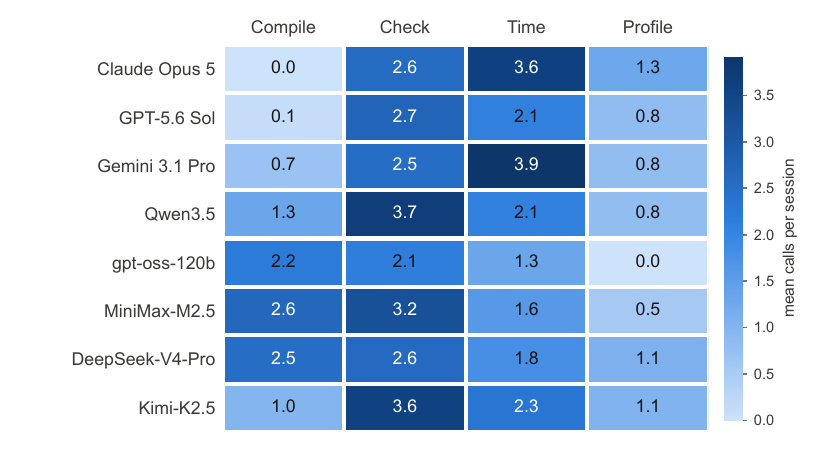}
  \caption{Verify-tool use during \gputools-mode generation, over the sessions behind the
  leaderboard's \gputoolsup rows (\tableRef{tab:leaderboard}).
  Each cell denotes the mean per-session calls a system makes to the different available GPU-verification tools ---compile the kernel, check its correctness, time it, or profile it with Nsight
  Compute (\texttt{ncu}).}
  \label{fig:tooluse}
\end{figure}

%% file: sections/appendix-harness-comparison.tex
\subsection{Common-harness comparison}
\label{app:harness-comparison}

The coding-agent harness can influence performance, so evaluating models
under a common harness helps distinguish model performance from that influence.
We generated new solutions with the same Claude Opus 5 and GPT-5.6 Sol models
using mini-SWE-agent on the same set of tasks, without (\oneshot) and with
(\gputools) GPU feedback.
We benchmarked these solutions using the same experimental setup as the
solutions generated with their native harnesses, Claude Code and Codex.

\tableRef{tab:harness-outcomes} summarizes the changes in Correct, Pass, and
\goldRelativeSpeedup using the main leaderboard's metrics
(\sectionRef{sec:scoring}).
Correct is the percentage of tasks solved correctly; Pass is the percentage
solved correctly while matching or exceeding \gold performance.
Gold-relative speedup is the geometric mean of \gold latency divided by
solution latency over correctly solved tasks.

\input{tables/tab-harness-outcomes}

Compared with their native harnesses, GPT's correctness is similar in both
modes; its pass rate increases slightly in \oneshot mode, while its
gold-relative speedup remains nearly unchanged.
For Claude, correctness improves most in \oneshot mode, while pass rate and
gold-relative speedup improve in both modes.
In particular, Claude \oneshot correctness increases from
\HCClaudeOneNativeCorrectPct with its native harness to
\HCClaudeOneMiniCorrectPct with mini-SWE-agent (+12.5 pp), and its pass rate
increases from \HCClaudeOneNativeGoldPct to \HCClaudeOneMiniGoldPct
(+15.6 pp).
These results suggest that mini-SWE-agent is a competitive harness.
\FloatBarrier

%% file: tables/tab-harness-outcomes.tex
\begin{table}[ht]
  \centering
  \small
  \setlength{\tabcolsep}{4pt}
  \caption{Changes with mini-SWE-agent relative to the native harnesses on the same set of tasks, using the metrics of \sectionRef{sec:scoring}. Each entry is the mini-SWE-agent metric minus the corresponding native harness metric. Correct and Pass changes are in percentage points (pp); the gold-relative speedup change is in $\times$.}
  \label{tab:harness-outcomes}
  \begin{tabular}{llrrr}
    \toprule
    \textbf{Model} & \textbf{Mode} & \textbf{$\Delta$Correct (pp)} & \textbf{$\Delta$Pass (pp)} & \textbf{\shortstack{$\Delta$Gold-relative\\speedup ($\times$)}} \\
    \midrule
    \modelClaudeFull & \oneshotup & +12.5 & +15.6 & +0.23 \\
    \modelGPTFull & \oneshotup & +0.6 & +5.0 & +0.03 \\
    \modelClaudeFull & \gputoolsup & +0.6 & +10.0 & +0.15 \\
    \modelGPTFull & \gputoolsup & -1.9 & +1.3 & -0.01 \\
    \bottomrule
  \end{tabular}
\end{table}

%% file: sections/appendix-hardware-comparison.tex
\subsection{Hardware coverage and hardware-tailored solutions}
\label{app:hardware-comparison}

Our main evaluation targets H100, while the source PRs report performance on a
range of devices (\tableRef{tab:hardware-origins}).
To examine whether system rankings generalize across GPUs, we additionally
evaluated \modelClaudeFull and \modelGPTFull, the two best-performing systems
in our H100 evaluation, on A100 in \gputools mode.

\input{tables/tab-hardware-origins}

For the A100 evaluation, we first screened the benchmark's \HWReleaseTasks
tasks for compatibility.
We excluded \HWArchitectureExcluded tasks whose \gold implementations require
capabilities of Hopper (H100) or newer GPU architectures, such as Tensor
Memory Accelerator kernels or blockwise FP8 matrix multiplication, leaving
\HWCandidates A100-compatible candidates.
To reduce hardware-specific selection bias, we measured their \source and
\gold implementations on A100 and applied the same admission criterion as in
the H100 evaluation: \gold must achieve at least $1.0\times$ speedup over
\source.
Retaining tasks that satisfied this criterion on both GPUs at selection
yielded \HWTasks tasks from \HWPRs PRs.

Agents were prompted to optimize for the target GPU.
For each model, task, and GPU, we evaluated one solution against \gold on that
GPU over the complete workload set.
\tableRef{tab:hardware-outcomes} reports the same evaluation metrics as
\sectionRef{sec:scoring}.
GPT has a pass-rate advantage on A100 (\HWAmpereModelGap percentage points),
while Claude leads on H100 (\HWHopperClaudePassAdvantage percentage points).
The model ordering therefore reverses between A100 and H100.

\input{tables/tab-hardware-outcomes}

%% file: tables/tab-hardware-origins.tex
\begin{table}[tbp]
  \centering
  \small
  \setlength{\tabcolsep}{4pt}
  \caption{Target hardware reported in source PRs. Other single models are A10G, H800, RTX 4090, AMD MI300X, and Ascend910B4. ``Several'' denotes multiple device models (e.g., A100/H100 or H100/B200). ``Not stated'' indicates that no target device was explicitly mentioned in public PR evidence.}
  \label{tab:hardware-origins}
  \begin{tabular}{lr@{\hspace{1em}}|@{\hspace{1em}}lr}
    \toprule
    Target hardware & Tasks & Target hardware & Tasks \\
    \midrule
    H100 & 20 & H20 & 3 \\
    B200 & 9 & A800 & 2 \\
    H200 & 5 & Other single accelerator models & 5 \\
    A100 & 4 & Several accelerator models & 10 \\
    B300 & 3 & Not stated & 99 \\
    \bottomrule
  \end{tabular}
\end{table}

%% file: tables/tab-hardware-outcomes.tex
\begin{table}[tbp]
  \centering
  \small
  \setlength{\tabcolsep}{4pt}
  \caption{Hardware-tailored solution performance on A100 and H100 in \gputools mode (\HWTasks tasks).}
  \label{tab:hardware-outcomes}
  \begin{tabular}{llrrr}
    \toprule
    \textbf{Model} & \textbf{GPU} & \textbf{\%Cor} & \textbf{\%Pass} & \shortstack{\textbf{Gold-relative} \\ \textbf{speedup}} \\
    \midrule
    \modelClaudeFull & A100 & 91\% & 48\% & 1.00 \\
    \modelClaudeFull & H100 & 95\% & 58\% & 1.07 \\
    \modelGPTFull & A100 & 97\% & 63\% & 0.99 \\
    \modelGPTFull & H100 & 92\% & 39\% & 0.79 \\
    \bottomrule
  \end{tabular}
\end{table}

%% file: sections/appendix-artifact.tex
\section{Artifact and reproducibility}
\label{app:artifact}

The first public release provides all \numTasks benchmark tasks and
benchmarking code.
Each task includes its \source and \gold implementations, workloads, and
upstream metadata.
The benchmarking code supports correctness checks and GPU performance
measurements using the protocol in \sectionRef{subsec:measurements}.
Extracted tasks contain code from upstream projects under their own licenses and
notice requirements.
The release therefore carries, per task, the source repository, revision,
license, and required attribution.